\documentclass{iopjournal}
\usepackage{amsmath, amssymb, amsthm}
\usepackage{booktabs}
\usepackage{cleveref}
\usepackage{longtable}
\usepackage{array}
\usepackage{multirow}
\usepackage[section]{placeins}
\usepackage{tikz}
\usepackage[numbers,sort&compress]{natbib}
\usetikzlibrary{positioning,arrows.meta}
\hypersetup{hypertexnames=false}
\newif\ifpreprintbuild
\preprintbuildtrue
\ifpreprintbuild
  \newcommand{\venuebanner}{Preprint}
\else
  \newcommand{\venuebanner}{Machine Learning: Science and Technology}
\fi
\renewcommand{\articletype}[1]{{\vspace*{-8mm}\noindent \Large \sf \venuebanner}

\vspace*{8mm} \noindent{\scriptsize \sf{\bfseries \MakeUppercase{#1}}}}
\providecommand{\excF}{e_{\mathcal F}}
\providecommand{\excU}{e_U}

\newif\ifgatedevidence
\gatedevidencefalse

\newcommand{\supprefdef}[2]{\expandafter\gdef\csname supprefnum:#1\endcsname{#2}}
\newcommand{\suppnum}[1]{%
  \ifcsname supprefnum:#1\endcsname\csname supprefnum:#1\endcsname
  \else\textbf{??}\PackageWarning{mlst}{Unresolved supplement reference '#1':
    run scripts/make_supp_refs.py after building supplement.tex}\fi}
\newcommand{\suppsec}[1]{Section~\suppnum{#1}}
\newcommand{\suppprop}[1]{Proposition~\suppnum{#1}}
\newcommand{\suppthm}[1]{Theorem~\suppnum{#1}}

\newcommand{\supptab}[1]{Table~\suppnum{#1}}
\newcommand{\suppfig}[1]{Figure~\suppnum{#1}}
\newcommand{\suppsecnum}[1]{\suppnum{#1}}
\newcommand{\supptabnum}[1]{\suppnum{#1}}

\IfFileExists{supp_refs.tex}{
\supprefdef{app:configuration}{E18}
\supprefdef{app:davis-kahan}{S3.5}
\supprefdef{app:empca-impl}{E7}
\supprefdef{app:extra-experiments}{E11}
\supprefdef{app:main-basis-tensor}{S7.5}
\supprefdef{app:main-displacement}{S7.11}
\supprefdef{app:of-derivations}{E4}
\supprefdef{app:product-gauge}{S3.2}
\supprefdef{app:proof-bridge-theorem}{S2.3}
\supprefdef{app:proof-exact-degeneracy}{S2.2}
\supprefdef{app:proof-main-theorem}{S2.1}
\supprefdef{app:proofs}{S2}
\supprefdef{app:representation-geometry}{S3.3}
\supprefdef{app:shift-joint}{E5}
\supprefdef{app:simulation}{E16}
\supprefdef{app:symbols}{E17}
\supprefdef{app:symmetry}{S3}
\supprefdef{app:untied}{E9.1}
\supprefdef{cor:supp-rank-one-nfpa}{S1.5}
\supprefdef{fig:mlst-hierarchy}{S1}
\supprefdef{fig:supp-cov-anatomy}{E1}
\supprefdef{fig:supp-excitation}{E2}
\supprefdef{fig:supp-hcp-reference}{S8}
\supprefdef{fig:supp-sample-equivalence}{S6}
\supprefdef{prop:mlst-local-displacement}{S7.3}
\supprefdef{prop:supp-first-order-crossing}{S4.1}
\supprefdef{prop:supp-restricted-bridge}{S1.4}
\supprefdef{prop:untied-optimum}{E9.1}
\supprefdef{rec:instrument-scope}{E15.4}
\supprefdef{sec:related}{E2}
\supprefdef{subsec:mlst-conventions}{S7.4}
\supprefdef{subsec:mlst-cresst}{S7.6}
\supprefdef{subsec:mlst-excitation}{S7.7}
\supprefdef{subsec:mlst-t22}{E15.5}
\supprefdef{subsec:mlst-tidmad}{E15.3}
\supprefdef{supp:access}{E12.3}
\supprefdef{supp:ai-provenance}{S13}
\supprefdef{supp:background-details}{S1.7}
\supprefdef{supp:batch1-t24d}{S5.4}
\supprefdef{supp:batch1-t25}{S5.2}
\supprefdef{supp:batch1-u1}{S5.1}
\supprefdef{supp:batch1-u2}{S5.3}
\supprefdef{supp:chronology}{E12}
\supprefdef{supp:closest-work}{E3}
\supprefdef{supp:conventions}{S1}
\supprefdef{supp:cov-anatomy}{E10.3}
\supprefdef{supp:cresst}{E10.6}
\supprefdef{supp:cumulant-scope}{S3.4}
\supprefdef{supp:design-notes}{E6}
\supprefdef{supp:displacement-items}{S1.6}
\supprefdef{supp:e2xplus}{S9.1}
\supprefdef{supp:enl}{S8}
\supprefdef{supp:excitation}{E10.5}
\supprefdef{supp:experiments}{E10}
\supprefdef{supp:first-order-crossing}{S4.3}
\supprefdef{supp:gates}{E10.2}
\supprefdef{supp:gwosc}{E10.7}
\supprefdef{supp:hcp-rnoise}{S12}
\supprefdef{supp:meg-slot}{S11}
\supprefdef{supp:moved-advisor}{S7.12}
\supprefdef{supp:moved-displacement}{S7.10}
\supprefdef{supp:moved-mapped-derivative}{S7.3}
\supprefdef{supp:moved-of}{S7.1}
\supprefdef{supp:moved-risk-example}{S7.2}
\supprefdef{supp:moved-supercdms}{E15.2}
\supprefdef{supp:moved-t25-detail}{S7.8}
\supprefdef{supp:moved-t25ns-detail}{S7.9}
\supprefdef{supp:oblique-risk}{S1.5.1}
\supprefdef{supp:proof-restricted-bridge}{S1.5}
\supprefdef{supp:proof-risk-identity}{S1.4}
\supprefdef{supp:real-complex}{S1.1}
\supprefdef{supp:rewrite-study-details}{E10.11}
\supprefdef{supp:sample-equivalence}{S9.2}
\supprefdef{supp:shr-map}{S10.1}
\supprefdef{supp:structural-prior}{E10.4}
\supprefdef{supp:successor}{S4}
\supprefdef{supp:successor-cressts}{E13.2}
\supprefdef{supp:successor-provenance}{E13.3}
\supprefdef{supp:successor-t19s}{S4.1}
\supprefdef{supp:successor-t20s}{S4.2}
\supprefdef{supp:successor-t21s}{E13.1}
\supprefdef{supp:successor-t22s}{S4.4}
\supprefdef{supp:t19-observables}{E8.1}
\supprefdef{supp:t22}{E10.9}
\supprefdef{supp:token-axis}{E6.1}
\supprefdef{supp:tr09}{S5.5}
\supprefdef{supp:y15-retrospective}{S4.3.1}
\supprefdef{supp:y19-prospective}{S9}
\supprefdef{supp:zc-baselines}{S10}
\supprefdef{tab:mlst-findings}{S24}
\supprefdef{tab:rec-evidence-map}{E33}
\supprefdef{tab:supp-chronology}{E27}
\supprefdef{tab:supp-cresst-channels}{E14}
\supprefdef{tab:supp-cresst-controls}{E15}
\supprefdef{tab:supp-cresst-loo}{E17}
\supprefdef{tab:supp-cresst-sens}{E16}
\supprefdef{tab:supp-gates}{E6}
\supprefdef{tab:supp-gwosc-local}{E19}
\supprefdef{tab:supp-gwosc-null}{E18}
\supprefdef{tab:supp-instruments}{E5}
\supprefdef{tab:supp-meg-slot}{S35}
\supprefdef{tab:supp-meg-slot-r2}{S36}
\supprefdef{tab:supp-observables}{E4}
\supprefdef{tab:supp-sample-equivalence}{S32}
\supprefdef{tab:supp-statements}{S1}
\supprefdef{tab:supp-t14-grid}{E9}
\supprefdef{tab:supp-t15-arms}{E7}
\supprefdef{tab:supp-t19-arms}{E8}
\supprefdef{tab:supp-t19s}{S3}
\supprefdef{tab:supp-t20-accounting}{E10}
\supprefdef{tab:supp-t20-fresh}{E11}
\supprefdef{tab:supp-t20-restarts}{E12}
\supprefdef{tab:supp-t20s}{S4}
\supprefdef{tab:supp-t21-cells}{E13}
\supprefdef{tab:supp-t22-band}{E25}
\supprefdef{tab:supp-t22-dependence}{E24}
\supprefdef{tab:supp-t22-files}{E22}
\supprefdef{tab:supp-t22-inference}{E23}
\supprefdef{tab:supp-t25-profiles}{S8}
\supprefdef{tab:supp-t25ns}{S14}
\supprefdef{tab:supp-t25ns-2}{S16}
\supprefdef{tab:supp-tidmad-files}{E21}
\supprefdef{tab:supp-tidmad-stage}{E20}
\supprefdef{tab:supp-u1-calibration}{S7}
\supprefdef{tab:supp-u2-channels}{S10}
\supprefdef{tab:supp-x3}{S18}
\supprefdef{tab:supp-x3-repr}{E32}
\supprefdef{tab:supp-y15-retrospective}{S5}
\supprefdef{tab:supp-y19-constants}{S27}
\supprefdef{tab:supp-y19-prospective}{S28}
\supprefdef{tab:supp-y19-sensitivity}{S29}
\supprefdef{tab:supp-zc-baselines}{S33}
\supprefdef{thm:mlst-bridge}{S1.6}
\supprefdef{thm:symmetry-axiomatic}{S3.1}
}{%
  \PackageWarning{mlst}{supp_refs.tex is absent: every supplement
    reference will print '??'.  Build supplement.tex, then run
    scripts/make_supp_refs.py (or use scripts/build_mlst.py).}}

\newtheorem{theorem}{Theorem}[section]
\newtheorem{proposition}[theorem]{Proposition}


\begin{document}

\articletype{Paper}

\title{When Does Separable Structure Pay? Restriction Cost and a Predicted Crossing Size in Noise-Weighted Reconstruction}

\author{Dowling Wong$^{*}$ and Markus Klute}

\affil{Institute of Experimental Particle Physics (ETP), Karlsruhe Institute of Technology, Germany}

\affil{$^{*}$Author to whom any correspondence should be addressed.}

\email{dowling.wong@kit.edu}


\newcommand{\yNineteenFitA}{2792}
\newcommand{\yNineteenFitB}{1091}
\newcommand{\yNineteenPredA}{2917}
\newcommand{\yNineteenPredB}{1208}
\newcommand{\yNineteenOmegaA}{0.083}
\newcommand{\yNineteenOmegaB}{0.084}
\newcommand{\yNineteenParF}{191}
\newcommand{\yNineteenParU}{2268}
\newcommand{\yNineteenParRatio}{0.084}
\newcommand{\yNineteenContrasts}{20}
\newcommand{\yNineteenFitGapA}{4}
\newcommand{\yNineteenFitGapB}{10}
\newcommand{\zcShrWins}{42}
\newcommand{\zcShrLosses}{28}
\newcommand{\certFactorFirst}{2.4}
\newcommand{\certFactorSecond}{3.8}
\newcommand{\yFifteenOmegaLo}{0.063}
\newcommand{\yFifteenOmegaHi}{0.065}
\newcommand{\yFifteenParF}{99}
\newcommand{\yFifteenParU}{1500}
\newcommand{\yFifteenParRatio}{0.066}

\newcommand{\seRelAQuarter}{66}
\newcommand{\seFactorAQuarter}{3.1}
\newcommand{\seRelAHalf}{44}
\newcommand{\seFactorAHalf}{1.8}
\newcommand{\seRelAOne}{\ensuremath{-}2}
\newcommand{\seFactorAOne}{0.98}
\newcommand{\seRelATwo}{\ensuremath{-}95}
\newcommand{\seFactorATwo}{0.51}
\newcommand{\seRelAFour}{\ensuremath{-}279}
\newcommand{\seFactorAFour}{0.26}
\newcommand{\seRelAQuarterCiLo}{65.1}
\newcommand{\seRelAQuarterCiHi}{66.4}
\newcommand{\seFactorAQuarterCiLo}{3.04}
\newcommand{\seFactorAQuarterCiHi}{3.12}
\newcommand{\seRelBQuarter}{63}
\newcommand{\seFactorBQuarter}{3.0}
\newcommand{\seRelBHalf}{40}
\newcommand{\seFactorBHalf}{1.8}
\newcommand{\seRelBOne}{\ensuremath{-}4}
\newcommand{\seFactorBOne}{0.95}
\newcommand{\seRelBTwo}{\ensuremath{-}98}
\newcommand{\seFactorBTwo}{0.50}
\newcommand{\seRelBFour}{\ensuremath{-}279}
\newcommand{\seFactorBFour}{0.26}
\newcommand{\seRelBQuarterCiLo}{62.8}
\newcommand{\seRelBQuarterCiHi}{63.7}
\newcommand{\seFactorBQuarterCiLo}{3.00}
\newcommand{\seFactorBQuarterCiHi}{3.09}
\newcommand{\seNAQuarter}{729}
\newcommand{\seRelPredAQuarter}{69}
\newcommand{\seRelControlLo}{90}
\newcommand{\seRelControlHi}{92}
\newcommand{\seFactorControlLo}{12.2}
\newcommand{\seFactorControlHi}{12.8}
\newcommand{\seControlExtrapFromN}{1208}
\newcommand{\seNeqControlTop}{142\,088}
\newcommand{\seGridTopGTwo}{11\,668}
\newcommand{\seRhoGTwoLo}{0.083}
\newcommand{\seRhoGTwoHi}{0.084}
\newcommand{\seCapGTwoLo}{11.9}
\newcommand{\seCapGTwoHi}{12.1}
\newcommand{\seCapControl}{12.1}
\newcommand{\seCapA}{12.0}
\newcommand{\seCapB}{11.9}
\newcommand{\seRhoGOneLo}{0.063}
\newcommand{\seRhoGOneHi}{0.065}
\newcommand{\seCapGOneLo}{15.5}
\newcommand{\seCapGOneHi}{16.0}
\newcommand{\seDevMaxGTwo}{6.2}
\newcommand{\seDevMaxGTwoGeom}{B}
\newcommand{\seDevMaxGTwoN}{2415}
\newcommand{\seDevMinGTwo}{1.9}
\newcommand{\seFactorDevGTwoLo}{2}
\newcommand{\seFactorDevGTwoHi}{5}
\newcommand{\seDevMaxGTwoCiLo}{5.2}
\newcommand{\seDevMaxGTwoCiHi}{10.5}
\newcommand{\seDevMaxControl}{1.3}
\newcommand{\seFactorDevControlHi}{6}
\newcommand{\seDevMaxThetaTwelve}{1.5}
\newcommand{\seDevMaxThetaTwentyFive}{4.0}
\newcommand{\seDevMaxThetaForty}{9.8}
\newcommand{\seDevMaxThetaFortyN}{1250}
\newcommand{\seNstarThetaForty}{488}
\newcommand{\seRelThetaZeroLo}{93}
\newcommand{\seRelThetaZeroHi}{94}
\newcommand{\seFactorThetaZeroLo}{15.2}
\newcommand{\seFactorThetaZeroHi}{16.5}
\newcommand{\seFactorThetaZeroLoInt}{15}
\newcommand{\seFactorThetaZeroHiInt}{17}
\newcommand{\seRelThetaZeroFourHundred}{93}
\newcommand{\seFactorThetaZeroFourHundred}{15}
\newcommand{\seFactorThetaZeroFourHundredWord}{fifteen}
\newcommand{\seNeqThetaZeroFourHundred}{6092}
\newcommand{\seGridTopGOne}{3200}
\newcommand{\seRelThetaTwelveFourHundred}{85}
\newcommand{\seFactorThetaTwelveFourHundred}{7.2}
\newcommand{\seRelThetaTwentyFiveFourHundred}{59}
\newcommand{\seFactorThetaTwentyFiveFourHundred}{2.6}
\newcommand{\seRelThetaTwelveTop}{35}
\newcommand{\seFactorThetaTwelveTop}{1.5}
\newcommand{\seThetaTwelveExtrapFromN}{800}
\newcommand{\seCellsTotal}{44}
\newcommand{\seCellsGTwoNonsep}{10}

\newcommand{\hcpCANegAtNstar}{26}
\newcommand{\hcpCAPosAtTwo}{25}
\newcommand{\hcpCBNegAtNstar}{27}
\newcommand{\hcpCBPosAtTwo}{29}
\newcommand{\hcpCControlDatesMin}{30}
\newcommand{\hcpCDateEnd}{2015-01-28}
\newcommand{\hcpCDateStart}{2013-06-24}
\newcommand{\hcpCEligible}{60}
\newcommand{\hcpCExcluded}{30}
\newcommand{\hcpCFitsPerDate}{4{,}500}
\newcommand{\hcpCFitsTotal}{135{,}000}
\newcommand{\hcpCGTwoBottom}{2}
\newcommand{\hcpCGTwoEvalTrain}{7}
\newcommand{\hcpCGTwoMiddle}{10}
\newcommand{\hcpCGTwoPhysical}{26}
\newcommand{\hcpCGTwoTop}{23}
\newcommand{\hcpCGTwoTrain}{4}
\newcommand{\hcpCGridTopA}{888}
\newcommand{\hcpCGridTopB}{444}
\newcommand{\hcpCInRangeA}{3}
\newcommand{\hcpCInRangeB}{2}
\newcommand{\hcpCIncluded}{30}
\newcommand{\hcpCInterHalfWidths}{0.12--0.15}
\newcommand{\hcpCInterMaxAbs}{0.09}
\newcommand{\hcpCInterMaxEnd}{0.24}
\newcommand{\hcpCIsoATopDecision}{undecided}
\newcommand{\hcpCIsoATopMean}{$-0.97$}
\newcommand{\hcpCIsoNegative}{12}
\newcommand{\hcpCIsoPositive}{1}
\newcommand{\hcpCIsoUndecided}{2}
\newcommand{\hcpCIterLimit}{1{,}848}
\newcommand{\hcpCLineSearch}{112{,}338}
\newcommand{\hcpCNMinimum}{18}
\newcommand{\hcpCNstarA}{222}
\newcommand{\hcpCNstarB}{111}
\newcommand{\hcpCOSFURL}{https://osf.io/n2rcu/}
\newcommand{\hcpCOptLimited}{114{,}187}
\newcommand{\hcpCOptLimitedStationary}{1}
\newcommand{\hcpCPZFiveOutcome}{FAILS}
\newcommand{\hcpCPZFourOutcome}{FAILS}
\newcommand{\hcpCPZOneOutcome}{HOLDS}
\newcommand{\hcpCPZThreeOutcome}{HOLDS}
\newcommand{\hcpCPZTwoOutcome}{NO CLAIM}
\newcommand{\hcpCRefANstar}{$-0.44$ [$-0.77$, $-0.10$]}
\newcommand{\hcpCRefATwo}{$0.56$ [$0.26$, $0.86$]}
\newcommand{\hcpCRefBNstar}{$-0.60$ [$-0.95$, $-0.25$]}
\newcommand{\hcpCRefBTwo}{$1.33$ [$0.99$, $1.67$]}
\newcommand{\hcpCSignMax}{29}
\newcommand{\hcpCSignMin}{25}
\newcommand{\hcpCStationary}{20{,}814}
\newcommand{\hcpCTwoNstarA}{444}
\newcommand{\hcpCTwoNstarB}{222}
\newcommand{\hcpCUpperA}{768--2{,}935}
\newcommand{\hcpCUpperB}{398--1{,}572}

\newcommand{\xoptFamilySize}{34}

\begin{abstract}
Multichannel detectors can reconstruct pulses by projecting noise-whitened records onto a learned subspace. Restricting that subspace to a channel-by-time product, so that channels share temporal shapes, cuts parameters (\yNineteenParF{} versus \yNineteenParU{} in our pulse-template example) but can exclude channel-dependent shapes. When does the restriction pay at training size $N$? In coordinates whitened by the true noise covariance, the restricted-minus-unrestricted risk splits exactly into an approximation cost and two estimation terms. The cost has a lower bound, computable before any fit from the clean-signal second moment, that is zero exactly when the optimum is separable. For a positive cost, a first-order expansion predicts a crossing size $N^\star$ below which the product subspace should win. On a simulated pulse-template generator, $N^\star$ was computed from the best-found product optimum and fixed before the confirmation fits; in two geometries restriction won at $N^\star/4$ and $N^\star/2$ and lost at $2N^\star$ and $4N^\star$, as prespecified. On a fixed-spectrum generator, Kronecker shrinkage beat both classes at strongly nonseparable optima and lost at separable ones. On measured MEG noise with injected signals, restriction won for separable signals as preregistered, but the crossing test was inconclusive and two predictions carried over from simulation failed. Amplitude and energy resolution were not measured. $N^\star$ is thus a design-stage forecast, computable from a simulator and a noise model; empirical selection is still needed once data exist.
\end{abstract}

\section{Introduction}
\label{sec:mlst-intro}

Low-temperature
detectors such as CRESST record pulses in temporally and spatially correlated noise \citep{angloher2025cresstpulshape,albakry2026supercdms}. The optimal
filter weights a fixed template by inverse noise covariance
\citep{szymkowiak1993signal,fixsen1993pulse,nucleus2026sensitivity}. For unknown or varying pulses,
subspaces can be learned under that metric. To handle channel pulse shapes
that depend on where the energy was deposited, the SuperCDMS multi-channel,
multi-template filter fits several channels with several unweighted-PCA
templates under a per-frequency cross-channel covariance
\citep{albakry2026supercdms}.

\begin{figure}[!htbp]
\centering
\includegraphics[width=\textwidth]{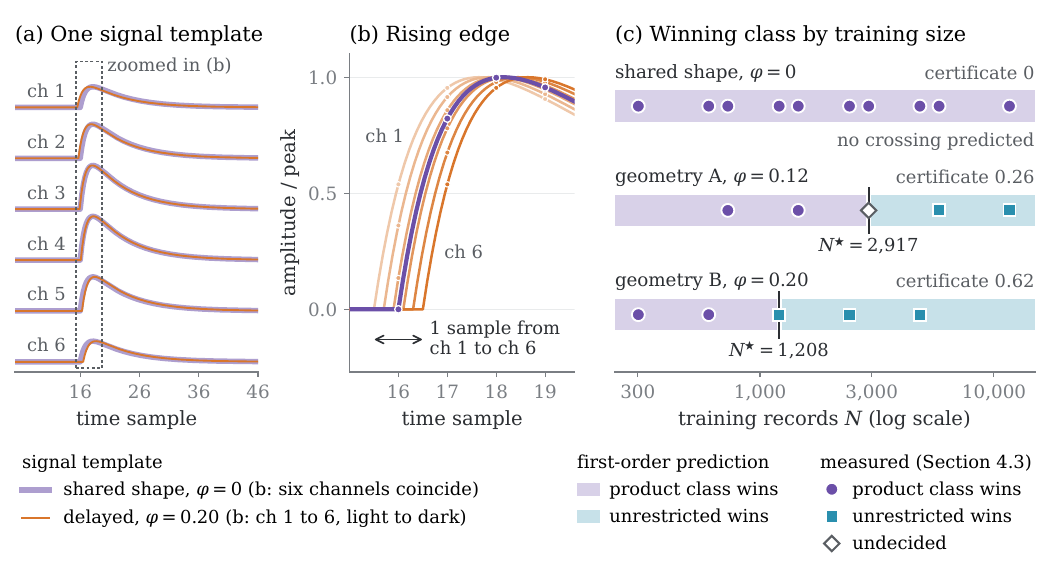}
\caption{Separable and nonseparable signals on the pulse-template generator of Section~\ref{subsec:mlst-prospective}. (a)~Its fastest template on six channels, without and with channel delay $\varphi$. (b)~Rising edge at unit peak. (c)~Predicted winning class against training size, with the measured signs of Figure~\ref{fig:mlst-y19-prospective} ($N^\star$: predicted crossing size; certificate: pre-fit lower bound on the restriction cost).}
\label{fig:mlst-signal-template}
\end{figure}

A separable channel-by-time subspace is the product of channel and time
subspaces, so channels share weighted temporal shapes. A channel-dependent delay or rise time breaks this (Figure~\ref{fig:mlst-signal-template}): restriction then
excludes the optimum but fits fewer parameters. When does it pay for a subspace learned from $N$ records and a noise covariance from a finite calibration sample? The \emph{population reference} is the unrestricted optimum under true noise covariance.
Separable covariances have estimators, shrinkage and tests
\citep{tsiligkaridis2013kronecker,masak2023separable,hoff2023core,masak2026testing},
and exactly structured subspace and dictionary estimators have rates or
first-order expansions
\citep{zhang2018tensor,shakeri2018minimax,roemer2014analytical}; neither says,
before fitting, whether a misspecified signal-side product restriction pays at
a given $N$. Channel-by-time shape alone implies
neither separable noise nor a separable signal class
(\suppfig{fig:mlst-hierarchy}; S labels refer to the Supplement).

\begin{figure}[!htbp]
\centering
\includegraphics[width=\textwidth]{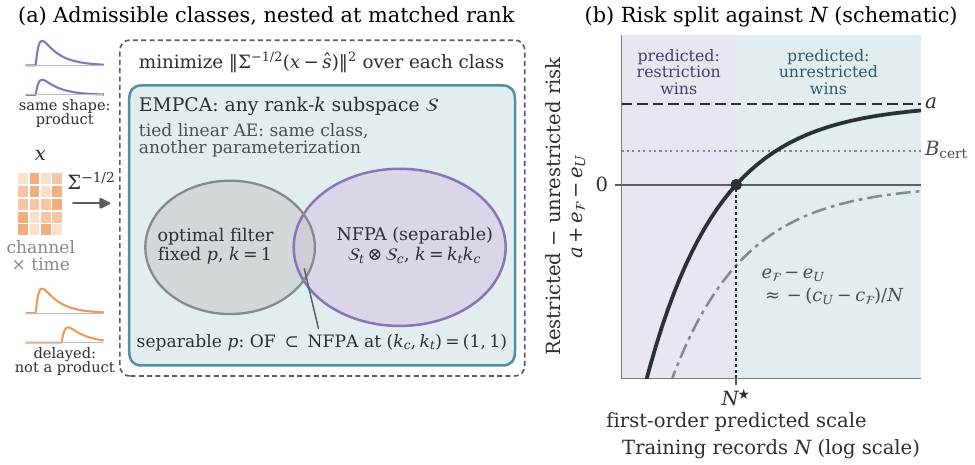}
\caption{Schematic, no data. (a)~At matched rank NFPA lies inside EMPCA, and the optimal filter (OF) is the
rank-one slice, inside NFPA only for a separable template.
(b)~Restricted-minus-unrestricted risk $a+\excF-\excU$: $a$ is the
population approximation cost of the product class, bounded below by the
certificate $B_{\mathrm{cert}}$; $\excF$ and $\excU$ are the fitted
restricted and unrestricted excess risks. Under Proposition~\ref{prop:mlst-first-order-crossing}, the first-order zero is $N^\star$; finite-sample signs are not guaranteed, and for $a=0$ restriction never loses to first order.}
\label{fig:mlst-schematic}
\end{figure}

``Unrestricted'' means a rank-$k$ subspace (expectation--maximization PCA,
EMPCA, or a tied linear autoencoder, AE); ``restricted'' means a product
subspace $\mathcal S_t\otimes\mathcal S_c$ of ranks $k_t$ and $k_c$,
$k=k_ck_t$, the noise-factored projection autoencoder (NFPA). The optimal
filter (OF) is the fixed-template rank-one member
(Figure~\ref{fig:mlst-schematic}a).

At a fixed noise metric, the restricted-minus-unrestricted risk difference splits exactly into a population approximation cost $a$ and two estimation terms. A certificate from known inequalities lower-bounds the cost. Under Proposition~\ref{prop:mlst-first-order-crossing}, the first-order scale $N^\star$ predicts that restriction pays below it and not above it (Figure~\ref{fig:mlst-schematic}); finite-sample signs are not guaranteed. For $a=0$, restriction never loses to first order. To first order, $N^\star\approx(1-\omega)\,c_U/a$, with $c_U$ and $c_{\mathcal F}$ the unrestricted and restricted estimation constants and $\omega=c_{\mathcal F}/c_U$ (Section~\ref{subsec:mlst-structural-prior}); with the certificate as the cost, $N^\star$ is fixed only within a factor of \certFactorFirst--\certFactorSecond{} (Section~\ref{sec:mlst-discussion}). On a second synthetic generator, the predicted $N^\star$ was fixed in advance, and the
contrast changed sign between half and twice it, as prespecified
(Section~\ref{subsec:mlst-prospective}). Measured noise marks the limit of this evidence. The single-channel CRESST data test only the noise metric.
On multichannel magnetoencephalography (MEG) noise with injected signals, the crossing test was
inconclusive because the certificate's upper limit on $N^\star$ lay beyond the
training grid on most dates, and two predictions carried over from simulation failed
(Section~\ref{sec:mlst-meg-slot}).

\paragraph{Contributions.}
For a channel-by-time readout, the channel and time marginals of the optimal
projector give a certificate that is computable from the clean-signal second moment
before any fit, even at the design stage, and is zero exactly when the optimum is
separable. The decomposition is elementary and both certificate inequalities are known
(Table~\ref{tab:mlst-known-new}).
\begin{enumerate}
\item \emph{Decomposition, certificate and exact-zero criterion.} Proposition~\ref{prop:mlst-risk-decomposition} and
Eq.~\eqref{eq:mlst-zero-bound}, the latter by a standard support argument;
first-order constants give $N^\star$
(Proposition~\ref{prop:mlst-first-order-crossing}).
\item \emph{A prospective test.} On a simulated pulse-template generator, the population $N^\star$ (from the best-found product optimum), fixed before any confirmation fit, met its prespecified sign
criterion (Figure~\ref{fig:mlst-y19-prospective}). There the restricted estimation
constant was under a tenth of the unrestricted one, so $N^\star$
depended mainly on the approximation cost and unrestricted constant.
Post hoc, restriction removed \seRelAQuarter\% and \seRelBQuarter\% of
unrestricted estimation error at $N^\star/4$, and the first-order constants fixed
in advance predicted \seRelPredAQuarter\% for geometry~A
(Section~\ref{subsec:mlst-prospective}).
\item \emph{Hard and soft structure.} On the fixed-spectrum generator, Kronecker
shrinkage beat the better of NFPA and EMPCA at strongly nonseparable optima and lost
at separable ones; post hoc, its risk-optimal weight tracked the scale of
$N^\star$, and the first-order rule chooses only between these two
(Section~\ref{subsec:mlst-prospective}).
\item \emph{Metric and calibration.} In simulation the product class never won
under an isotropic metric, and estimated noise covariances mostly shifted the
comparison toward restriction, less as calibration grew.
Contrary to registered predictions, on measured MEG noise it also won without
noise weighting, and no calibration shift was detected
(Section~\ref{sec:mlst-meg-slot}).
\end{enumerate}
Also reported: first-order effects of covariance errors on the learned
subspace (\suppprop{prop:mlst-local-displacement}; no calibration estimate here was in its
local domain), a nonlinear comparison whose two prespecified control
expectations failed (\suppsec{supp:enl}), and earlier studies and failed
auxiliary predictions (\suppsec{supp:moved-advisor}).

\subsection{Related work}
\label{subsec:mlst-related}

Table~\ref{tab:mlst-known-new} summarizes the attribution. Weighted and probabilistic low-rank models
\citep{gabriel1979lower,srebro2003weighted,tipping1999probabilistic,rubin1982algorithms,bailey2012principal,yu2020optimal}
and spiked-covariance theory
\citep{johnstone2001distribution,baik2005phase,paul2007asymptotics,marchenko1967distribution}
frame estimation and recoverability; weighted \citep{delchambre2015weighted}
and heteroskedastic \citep{zhang2022heteropca} PCA estimate subspaces under
non-white noise without a product restriction. Basis compression \citep{bal2026triality}, detector denoising
\citep{parker2026xenon} and learned measurement geometry
\citep{qasim2019gravnet,kieseler2020objectcondensation,young2026panda}
address related questions.

\paragraph{Separable structure at finite sample size.}
For covariances this trade-off is studied directly: separable expansions trade
bias against variance through the number of separable terms
\citep{masak2023separable}, Kronecker-product-expansion estimators have rates in the separation rank \citep{tsiligkaridis2013kronecker,greenewald2015robust}, and separability can be tested \citep{aston2017tests,sung2025testing,masak2026testing}. Two-sided low-rank models
\citep{ye2005glram}, minimax-optimal low-Tucker-rank estimation
\citep{zhang2018tensor} and Kronecker-structured dictionaries, whose sample
complexity scales with the sum rather than the product of the factor sizes
\citep{shakeri2018minimax}, are unweighted signal-side relatives. Hung et al.\ \citep{hung2012multilinear} derived the asymptotic efficiency gain of order-two multilinear over vectorized PCA when the product structure holds; here it may not. Our
class is a hard product at a fixed noise metric, and the certificate is an
exact-zero population bound, not a rate or a test.
\begin{table}[!htbp]
\centering\small
\caption{Known ingredients and the uses made here.}
\label{tab:mlst-known-new}
\begin{tabular}{@{}>{\raggedright\arraybackslash}p{0.36\linewidth}>{\raggedright\arraybackslash}p{0.35\linewidth}>{\raggedright\arraybackslash}p{0.22\linewidth}@{}}
\toprule
Component & Status & Where \\
\midrule
Whitening; OF / weighted PCA / tied AE / separable unification
& Known \citep{aitken1936least,turin1960introduction,kay1993fundamentals,szymkowiak1993signal,fixsen1993pulse,allen2014gls,baldi1989neural,bourlard1988auto,plaut2018principal,kunin2019loss}
& Section~\ref{sec:mlst-theory} \\
Product class: multilinear PCA and Kronecker covariance estimation
& Known \citep{lu2008mpca,kolda2009,delathauwer2000mlsvd,zhang2019matrixnormal,werner2008kronecker,tsiligkaridis2013kronecker,vanloan1993kronecker}
& Section~\ref{subsec:mlst-hierarchy} \\
Fixed-affine risk identity
& Known ingredients, new use \citep{mallows1973cp,stein1981estimation}
& Prop.~\ref{prop:mlst-risk-identity} \\
Covariance-error anatomy
& Invariant-subspace specialization; pairwise reading \citep{stewart1990matrix,davis1970rotation,yu2015useful,li1998relative}
& \suppprop{prop:mlst-local-displacement} \\
Restriction decomposition and pre-fit certificate
& Known inequalities; new identification, exact-zero criterion, pre-fit bound \citep{vulei2013,ghadiri2023coreshapes}
& Prop.~\ref{prop:mlst-risk-decomposition}, Eq.~\eqref{eq:mlst-zero-bound} \\
Unrestricted estimation term $\excU$
& Known excess-risk bounds for empirical PCA \citep{reisswahl2020pca} and rates for a well-specified Tucker class \citep{zhang2018tensor}; neither covers a misspecified $\excF$ or $\excF-\excU$
& Eq.~\eqref{eq:mlst-risk-decomposition} \\
First-order crossing size
& Standard local expansions \citep{murata1994nic}; new combination; prespecified sign criterion met (second generator)
& Section~\ref{subsec:mlst-structural-prior} \\
\bottomrule
\end{tabular}
\end{table}

\paragraph{The nearest multi-channel comparator.}
The SuperCDMS filter's templates may form a product span while its noise
covariance is not separable. The comparison here does not
benchmark that filter. Cross-channel noise decorrelation is also used in
bolometer arrays \citep{mancini2012noise} (loss-geometry background:
\suppsec{supp:moved-advisor}).

\makeatletter\let\mlst@secFB\@fb@secFB \let\@fb@secFB\relax\makeatother
\section{Background: covariance geometry and target risks}
\label{sec:mlst-model}

\subsection{Model, whitening and the common objective}
\label{subsec:mlst-objective}

Write the measurement as
\begin{equation}
    x_i = s_i + n_i,\qquad
    n_i\sim\mathcal{N}_{\mathbb{C}}(0,\Sigma),\qquad
    \Sigma\succ0,\qquad i=1,\dots,N,
    \label{eq:mlst-generative}
\end{equation}
with $x_i\in\mathbb{C}^{d}$ a single trace or a vectorized channel--time block,
$s_i$ the structured response and $\Sigma$ the realized noise covariance. The
signal has second moment $R_s=\mathbb{E}[ss^{\dagger}]$, and centred,
uncorrelated signal and noise give $R_x=R_s+\Sigma$. The learner is given a
supplied $\hat\Sigma$; Sections~\ref{sec:mlst-model}--\ref{sec:mlst-controlled}
assume $\hat\Sigma=\Sigma$, and Section~\ref{subsec:mlst-local} relaxes this.
We use the complex circular convention; real coordinates replace $\dagger$ by
$T$ (\suppsec{supp:conventions}). Whitening by $\Sigma^{-1/2}$ makes the noise
isotropic, and up to constants the Gaussian negative log-likelihood of a
reconstruction $\hat s$ is
\begin{equation}
    \chi^{2}(\hat s)=(x-\hat s)^{\dagger}\Sigma^{-1}(x-\hat s)
    =\bigl\|\Sigma^{-1/2}(x-\hat s)\bigr\|_{2}^{2}.
    \label{eq:mlst-chi2}
\end{equation}
Every method here minimizes \eqref{eq:mlst-chi2} over a different admissible
set $\mathcal{F}$ (Table~\ref{tab:mlst-hierarchy}). The
isotropic loss $N^{-1}\sum_i\|x_i-\hat x_i\|_2^{2}$ coincides with
\eqref{eq:mlst-chi2} up to scale exactly when $\Sigma=\sigma^{2}I$. Otherwise
the same class, rank and data can reach very different subspaces (a
\emph{metric-induced subspace change}; \suppsec{subsec:mlst-conventions}).

\subsection{Which risk the weighted residual predicts}
\label{subsec:mlst-risks}

The likelihood fixes a residual geometry but not which scientific error it
makes small, so each claim below names its target. For a reconstruction
$\hat x=\hat x(x)$ of $x=s+n$, four risks are in play (real coordinates): the
observation residual
$\mathcal{R}_{\mathrm{obs}}=\mathbb{E}\,(x-\hat x)^{T}\Sigma^{-1}(x-\hat x)$;
the whitened clean-signal risk
$\mathcal{R}_{\mathrm{clean},\Sigma}=\mathbb{E}\,(s-\hat x)^{T}\Sigma^{-1}(s-\hat x)$;
the Euclidean clean-signal risk
$\mathcal{R}_{\mathrm{clean},I}=\mathbb{E}\,\|s-\hat x\|_{2}^{2}$; and the
physical-parameter risk
$\mathcal{R}_{\vartheta}=\mathbb{E}\,\|\hat\vartheta-\vartheta\|^{2}$.

\begin{proposition}[Fixed affine-estimator risk identity]
\label{prop:mlst-risk-identity}
Work in real whitened coordinates, $y=\Sigma^{-1/2}x=t+w$.  Let $\hat y=By+b$
be an affine reconstruction with $(B,b)$ fixed (fitted on other data, or
population quantities), and let the evaluation noise satisfy, conditionally
on $(B,b)$, $\mathbb{E}[w]=0$, $\mathbb{E}[ww^{T}]=I$ and
$\mathbb{E}[tw^{T}]=0$.  Then
\begin{equation}
    \mathcal{R}_{\mathrm{clean},\Sigma}
    =\mathcal{R}_{\mathrm{obs}}+2\operatorname{tr}(B)-d .
    \label{eq:mlst-risk-correction}
\end{equation}
Every idempotent $B$ of rank $k$, orthogonal or oblique, has
$\operatorname{tr}B=k$ and correction $2k-d$; a shrinkage estimator
$B=\sum_j\beta_ju_ju_j^{T}$ has correction $2\sum_j\beta_j-d$.
\end{proposition}

By Proposition~\ref{prop:mlst-risk-identity}, a held-out weighted
residual orders expected whitened clean-signal risk for maps of equal trace
under a correct covariance (unbiased-risk accounting
\citep{mallows1973cp,stein1981estimation}; \suppsec{supp:proof-risk-identity}).
Finite-sample orderings can differ, unequal traces need the correction, and
nonlinear or data-dependent maps fall outside the identity, which also implies
nothing about Euclidean clean-signal or physical-parameter risk; the two
clean-signal risks can even order maps oppositely (Sections~\suppsecnum{supp:moved-risk-example}
and~\suppsecnum{supp:background-details}). An advantage in the training
objective is expected by construction and is not a finding.
\label{subsec:mlst-predictions}

\makeatletter\let\@fb@secFB\mlst@secFB\makeatother
\subsection{Admissible representation classes}
\label{subsec:mlst-hierarchy}
\label{sec:mlst-theory}

Table~\ref{tab:mlst-hierarchy} lists the four admissible sets; its rows are \emph{families} of admissible
subspaces, and nothing in it is fitted. A template whose pulse shape differs
between channels is not a product.

\begin{table}[!htbp]
\centering
\small
\caption{One $\Sigma^{-1}$-orthogonal projection, four admissible classes
($C$ channels, $T$ time samples, $d=CT$); ``degenerates to'' names the exact
coincidence under the stated condition.}
\label{tab:mlst-hierarchy}
\begin{tabular}{@{}>{\raggedright\arraybackslash}p{0.16\linewidth}>{\raggedright\arraybackslash}p{0.22\linewidth}>{\raggedright\arraybackslash}p{0.24\linewidth}>{\raggedright\arraybackslash}p{0.30\linewidth}@{}}
\toprule
class & admissible $\hat s$ & free parameters & degenerates to \\
\midrule
optimal filter & $\alpha p$, $p$ known & $\alpha\in\mathbb{C}$ & --- \\
EMPCA (rank $k$) & $\hat s\in\mathcal{S}$, $\dim\mathcal{S}=k$ & Grassmannian $\mathrm{Gr}(k,d)$ & OF at $k=1$ when the fitted basis spans $p$; not automatic at $k>1$ \\
tied linear AE & as EMPCA, $P^{\dagger}\Sigma^{-1}P=I_k$ & $P\in\mathbb{C}^{d\times k}$ & EMPCA exactly (\suppthm{thm:mlst-bridge}) \\
NFPA (separable) & $\mathcal{S}=\mathcal{S}_t\otimes\mathcal{S}_c$ & $\mathrm{Gr}(k_c,C)\times\mathrm{Gr}(k_t,T)$ & EMPCA iff an unrestricted optimum is separable; joint-channel OF at $(1,1)$ for a separable template \\
\bottomrule
\end{tabular}
\end{table}

\phantomsection\label{subsec:mlst-bridge}%
Whitening turns the tied linear-autoencoder objective into ordinary rank-$k$
PCA of the whitened second moment, so its global optima coincide with EMPCA,
uniquely when the $k$th eigengap is positive. The equivalence is deterministic
and holds for any data and symmetric positive-definite (SPD) weight; it concerns the optima, and
optimization dynamics may differ (proof in
\suppsec{app:proof-bridge-theorem}).

\subsection{Estimator realizations}
\label{sec:mlst-estimators}
\label{subsec:mlst-of}
\label{subsec:mlst-empca}
\label{subsec:mlst-ae}
\label{subsec:mlst-nfpa}

The optimal filter's amplitude,
noise variance and mismatch bias, and its equivalence with rank-one weighted
PCA, are in \suppsec{supp:moved-of}.
A learned weighted subspace minimizes
\begin{equation}
\min_{U,\{c_i\}}\frac1N\sum_i(x_i-Uc_i)^{\dagger}\Sigma^{-1}(x_i-Uc_i),
\label{eq:mlst-rankk}
\end{equation}
whose global solution is PCA of the whitened observations. With separable noise and column stacking, the product
class reconstructs a channel--time block through
\begin{equation}
\tilde Z=\Sigma_c^{-1/2}Z(\Sigma_t^{-1/2})^T,\qquad
\hat{\tilde Z}=P_c\tilde ZP_t^T,\qquad P_a=U_aU_a^{\dagger}.
\label{eq:mlst-nfpa-convention}
\end{equation}
The factors have orthonormal columns and ranks $k_c,k_t$. Alternating per-axis
eigendecompositions implements multilinear PCA in the supplied metric;
its nonconvex optimization is treated as best-found. The subspace parameter
count falls from $k(CT-k)$ to $k_c(C-k_c)+k_t(T-k_t)$. 

Write $K=\Sigma^{-1/2}R_s\Sigma^{-1/2}$ for the whitened clean-signal second moment and $R_K(P)=\operatorname{tr}K-\operatorname{tr}(PK)$ for a rank-$k$ projector $P$. At the exact metric, $\operatorname{tr}(P(K+I))=\operatorname{tr}(PK)+k$ for every rank-$k$ orthogonal projector, product class included ($k=k_ck_t$): fitting whitened observations targets the same population optima as $R_K$ (\suppsec{supp:oblique-risk}, including the centring convention).

\section{Population reference and restriction certificate}
\label{subsec:mlst-structural-prior-theory}

Holding the metric fixed, the fourth class \emph{restricts} the learned
subspace of a two-axis measurement $Z\in\mathbb{C}^{C\times T}$. Vectorizing
by column stacking, so that
$\operatorname{vec}(AZB)=(B^{T}\!\otimes A)\operatorname{vec}(Z)$, separable
noise is $\Sigma=\Sigma_t\otimes\Sigma_c$. NFPA admits only $\mathcal{S}_t\otimes\mathcal{S}_c$ and solves
the same objective over a product Grassmannian. It equals the unrestricted
optimum exactly when an unrestricted optimum is separable
(\suppprop{prop:supp-restricted-bridge}).

All statements below are in coordinates whitened by the true $\Sigma$. For
separable noise, $\Sigma^{-1/2}=\Sigma_t^{-1/2}\otimes\Sigma_c^{-1/2}$ maps
product subspaces to product subspaces, so the whitened product class is the
physical channel-by-time class; for nonseparable noise it need not be, and the
certificate and $N^\star$ are not established for the physical class (\suppsec{supp:oblique-risk}). Section~\ref{sec:mlst-meg-slot} applies them there outside their stated scope.

\begin{proposition}[Exact risk decomposition and a lower bound on the restriction cost]
\label{prop:mlst-risk-decomposition}
In true-whitened coordinates, take $K\succeq0$ and $R_K$ as in Section~\ref{sec:mlst-estimators},
with $k=k_ck_t$ and eigenvalues $\lambda_1(K)\ge\lambda_2(K)\ge\cdots$ of $K$; let $P^{\star}_U$ be the
top-$k$ eigenprojector of $K$ with gap $\Delta_k=\lambda_k(K)-\lambda_{k+1}(K)$; let
$\mathcal F$ be the compact set of product projectors in these coordinates and
$P^{\star}_{\mathcal F}\in\arg\min_{\mathcal F}R_K$.  Then for any fitted
$\hat P_{\mathcal F}\in\mathcal F$ and any fitted rank-$k$ projector $\hat P_U$,
\begin{equation}
    R_K(\hat P_{\mathcal F})-R_K(\hat P_U)
    =\underbrace{R_K(P^{\star}_{\mathcal F})-R_K(P^{\star}_U)}_{a\ \ge\ 0}
    +\underbrace{R_K(\hat P_{\mathcal F})-R_K(P^{\star}_{\mathcal F})}_{\excF\ \ge\ 0}
    -\underbrace{R_K(\hat P_U)-R_K(P^{\star}_U)}_{\excU\ \ge\ 0},
    \label{eq:mlst-risk-decomposition}
\end{equation}
an identity, and for every $P_F\in\mathcal F$
\begin{equation}
\begin{aligned}
    R_K(P_F)-R_K(P^{\star}_U)&\ \ge\ \Delta_k\bigl(k-\operatorname{tr}(P_FP^{\star}_U)\bigr),\\
    \operatorname{tr}(P_FP^{\star}_U)&\ \le\
      \min\Bigl\{k,\ \textstyle\sum_{i\le k_c}\lambda_i(M_c),\ \sum_{i\le k_t}\lambda_i(M_t)\Bigr\},
\end{aligned}
    \label{eq:mlst-restriction-bound}
\end{equation}
where $M_c=\operatorname{tr}_tP^{\star}_U$ and $M_t=\operatorname{tr}_cP^{\star}_U$
are the partial traces of $P^{\star}_U$ (each positive semidefinite of trace
$k$, so the cap $k$ in \eqref{eq:mlst-restriction-bound} is automatic).  Hence
$a$ is bounded below by a quantity computed from $K$ alone; and, separately,
$a=0$ if and only if $P^{\star}_U\in\mathcal F$ when $\Delta_k>0$.
\end{proposition}

Neither inequality in \eqref{eq:mlst-restriction-bound} is new. The first is
the curvature lemma of Vu and Lei \citep[Lemma~4.2]{vulei2013}, extended to
the Fantope by Vu et al.\ \citep[Lemma~3.1]{vu2013fantope}. The second is
Ky~Fan's maximum principle \citep{kyfan1949,bhatia1997matrix} through the
partial trace, equal to the per-mode multilinear Eckart--Young--Mirsky bound
\citep[Lemma~A.3]{ghadiri2023coreshapes}. What this paper adds is the
identification: for a channel-by-time readout, $M_c$ and $M_t$ are the
channel and time marginals of the optimal projector, computable from the
clean-signal second moment \emph{before any fit}
(proof: Appendix~\ref{app:main-restriction}).

Write $s_c=\sum_{i\le k_c}\lambda_i(M_c)$, $s_t=\sum_{i\le k_t}\lambda_i(M_t)$
and call the computable bound $B_{\mathrm{cert}}=\Delta_k\bigl(k-\min\{k,s_c,s_t\}\bigr)$
the \emph{certificate}. Both marginals are positive semidefinite with trace $k$, so $s_c,s_t\le k$, and
$B_{\mathrm{cert}}=0$ requires \emph{both} sums to reach $k$; saturating one
factor is not enough. Under the proposition's hypotheses that is exactly the
separable case:
\begin{equation}
    B_{\mathrm{cert}}=0
    \iff s_c=s_t=k
    \iff P^{\star}_U\in\mathcal F
    \iff a=0
    \qquad(\Delta_k>0),
    \label{eq:mlst-zero-bound}
\end{equation}
proved in Appendix~\ref{app:main-restriction} by a standard
support argument \citep{renner2005security}. Certifying that a covariance is a
sum of Kronecker products of positive semidefinite factors is NP-hard
\citep{song2023separability}; for one product subspace,
Eq.~\eqref{eq:mlst-zero-bound} needs one eigenprojector and two partial-trace
spectra.

The certificate does not by itself choose the class. Whether restriction pays
at a given $N$ also depends on the estimation terms $\excF$ and $\excU$, whose
first-order constants Section~\ref{subsec:mlst-structural-prior} uses.
The certificate requires the population clean second moment $K$, known in the
synthetic studies (used there with the true $\Sigma$) and otherwise replaced by
a proxy. Under the exact metric $K$ is identified from unlabelled whitened
observations, $\mathbb E[yy^{T}]=K+I$ for centred signal and independent noise, so a plug-in $B_{\mathrm{cert}}(\hat K)$ can be
computed before any restricted fit, with its own sampling error. This certificate and naive and bias-corrected plug-in $N^\star$, all from training records,
are evaluated in \suppsec{supp:e2xplus}; their limits are in
Section~\ref{sec:mlst-limitations}.

\paragraph{Linearity as a nested restriction.}
The same identity holds for any classes nested by inclusion, with population
infima. A wide enough bottleneck autoencoder with affine code and output
contains the rank-$k$ affine maps. The projector certificate does not transfer, and fitted contrasts do not identify
the nonlinear infimum (\suppsec{supp:enl}).

\section{Finite-sample restriction and metric choice}
\label{sec:mlst-controlled}

This section tests the crossing in simulation, where $K$ and $\Sigma$ are
known: at fixed spectrum (Section~\ref{subsec:mlst-structural-prior}), across
noise metrics (Section~\ref{subsec:mlst-factorial}) and prospectively on a
second generator (Section~\ref{subsec:mlst-prospective}).

\paragraph{How to read the results.}
All learners in a comparison are trained on the same records and scored by
clean risk in the true metric; a negative class contrast means restriction wins. An \emph{arm} is a
metric--class combination; a \emph{cell} is one geometry and training size
(and, where named, metric). The fitting metric is the true $\Sigma$ (the
\emph{oracle metric}), a calibration estimate or the identity. Intervals are simultaneous 95\%
intervals over each study's family: a max-$|t|$ bootstrap over the six sizes
of each geometry in the fixed-spectrum study (no adjustment across geometries), Bonferroni Student-$t$ over all
contrasts elsewhere. A contrast is \emph{decided} when its interval excludes
zero, and a crossing is \emph{bracketed} by adjacent sizes with decided
opposite signs, never interpolated. \emph{Prespecified} criteria were fixed in
a written protocol before the data were drawn and are reported as met or not
met; \emph{post hoc} readings were chosen after the outcomes were known. A fit
is \emph{optimization-limited} when its selected restart was not stationary or
the restart spread reaches the class contrast; such cells are kept (hollow
markers; claim status: \supptab{tab:mlst-findings}). Experiment code and
reductions were written and run by AI agents under protocols written by D.W. (Use of generative AI; \suppsec{supp:ai-provenance}).

\paragraph{The generator.}
The controlled comparisons of Sections~\ref{sec:mlst-controlled}--\ref{subsec:mlst-local} use one synthetic geometry, defined in the whitened coordinates of the true noise. It is a Gaussian latent model without pulse shapes; the prospective check of Section~\ref{subsec:mlst-prospective} uses a second generator built from pulse templates, and the non-Gaussian variants (\suppsec{supp:tr09} and \suppsec{supp:enl}) change only the signal law on this geometry. A whitened record is $z=\Sigma^{-1/2}x=s+n\in\mathbb R^{d}$ with $d=CT=8\times32=256$, centred Gaussian signal $s\sim\mathcal N(0,K(\theta))$ and independent noise $n\sim\mathcal N(0,I)$. The clean second moment $K(\theta)=V(\theta)\operatorname{diag}(\mu)V(\theta)^{T}$ has a fixed spectrum: top eigenvalues $\mu=(12, 11, 10, 9, 8, 7)$, so $k=6$ with gap $\Delta_{6}=4$, then a geometric tail from $3.0$ to $0.02$ over the other $250$ coordinates ($\operatorname{tr}K=206.6$, signal-to-noise ratio $0.81$ per coordinate). The geometry knob is $V(\theta)=V_{\mathrm{sep}}\exp(\theta\Xi)$ with a fixed generator $\Xi$ drawn once: at $\theta=0$ the top-$k$ eigenspace is a product subspace with $(k_c,k_t)=(2,3)$, and $\theta\in\{0, 0.12, 0.25, 0.4\}$ rotates it off the product class with every eigenvalue, hence trace, rank and gap, unchanged. Both learners see the same $N$ records, $N\in\{400, 800, 1000, 1250, 1600, 3200\}$, in $24$ seeds per cell: top-$k$ PCA of the centred sample second moment (unrestricted) and alternating least squares over the product class, best of $4$ restarts by training loss (restricted); the factorial and prospective studies use projected-gradient ascent (\suppsec{supp:y19-prospective}). The scored quantity is the exact clean risk $R_K(P)=\operatorname{tr}K-\operatorname{tr}(PK)$ of the fitted projector, and the class contrast $D_P=R_K(\hat P_{\mathcal F})-R_K(\hat P_U)$ is negative when restriction wins. $D_P$ omits the intercept term of the fitted mean and changes sign at the same $N$ as the affine contrast of Proposition~\ref{prop:mlst-first-order-crossing}. The factorial study (Section~\ref{subsec:mlst-factorial}) reuses this geometry in measurement coordinates under a separable coloured noise $\Sigma=\Sigma_t\otimes\Sigma_c$ with $(\Sigma_c)_{ij}=0.4^{|i-j|}$ and $(\Sigma_t)_{ij}=0.7^{|i-j|}$, estimated from $m\in\{64, 256, 1024\}$ noise records.

\subsection{Crossings at fixed spectrum}
\label{subsec:mlst-structural-prior}

\begin{figure}[!htb]
\centering
\includegraphics[width=\textwidth]{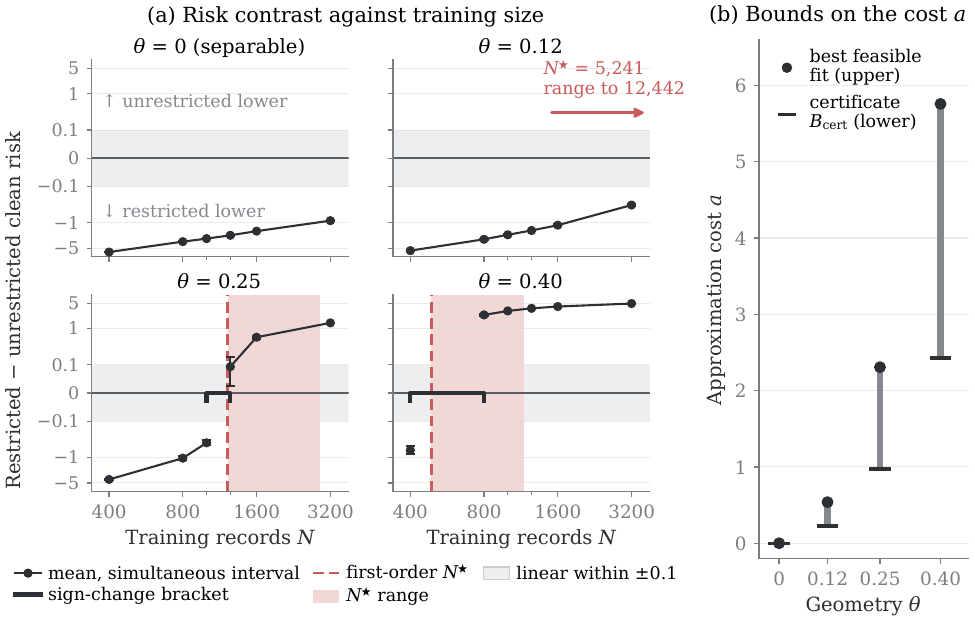}
\caption{Fixed-spectrum geometry study, drawn from retained, checksummed reductions (\hyperref[sec:mlst-availability]{Data and code availability}). (a)~Restricted-minus-unrestricted clean
risk against training size $N$ for four geometries $\theta$ ($\theta=0$
separable): means over 24 seeds with simultaneous 95\% bootstrap intervals
over the six sizes of each $\theta$, all
excluding zero.
Markers are joined only between same-sign neighbours; black brackets mark the
measured sign changes; the axis is linear inside the grey band ($\pm0.1$)
and logarithmic beyond. Dashed line: first-order $N^\star$ with the best feasible approximation cost (\supptab{tab:supp-y15-retrospective});
the pink band extends to the value obtained with the certificate in place of
that cost; both were computed after the sign changes were measured. (b)~Certificate lower bound and best feasible upper bound on the
approximation cost $a$ (\supptab{tab:supp-t20s}).}
\label{fig:mlst-structural-prior}
\end{figure}

On this generator, rotating the signal subspace further from the product
class at fixed spectrum moved
the observed crossing to smaller $N$ (Figure~\ref{fig:mlst-structural-prior}). The risk contrast changes sign between
$N=1000$ and $1250$ at $\theta=0.25$ and between $400$ and $800$ at
$\theta=0.40$; none is observed through $N=3200$ at $\theta=0.12$. Fits agreed across
restarts to about $10^{-14}$. The certificate lower-bounds the population
approximation cost and the best feasible product subspace upper-bounds it; the
two bounds differ by a factor of $2.4$ at each nonseparable geometry
(Figure~\ref{fig:mlst-structural-prior}b). The prespecified
$c_1/N+c_2/N^2$ scaling model passes for the unrestricted excess risk at all
four geometries but fails for the class contrast at $\theta=0.12$; the band
statistics are in \suppsec{supp:successor-t20s}.

\begin{proposition}[First-order crossing size]
\label{prop:mlst-first-order-crossing}
Work in true-whitened coordinates with $\mathcal F$ as in Proposition~\ref{prop:mlst-risk-decomposition}. Assume centred Gaussian signal and independent Gaussian noise, an exact metric, a positive eigengap, a positive-definite Hessian in a chart of the product projectors, locally convergent fits and expectation remainders $o(1/N)$. For centred divisor-$N$ covariance fits whose intercept is the sample mean, the affine clean-risk contrast $D(N)$, product minus unrestricted, satisfies
$\mathbb E D(N)=a+(c_{\mathcal F}-c_U+a)/N+o(1/N)$.
If $a>0$ and $c_U-c_{\mathcal F}>a$, its leading-order zero is
$N^\star=(c_U-c_{\mathcal F})/a-1$.
\end{proposition}
Here $c_U=\sum_{i\le k<j}\ell_i\ell_j/(\ell_i-\ell_j)$, with
$\ell_i=\lambda_i(K)+1$, is the first-order constant of the unrestricted
excess risk, and $c_{\mathcal F}=\tfrac12\operatorname{tr}(H^{-1}\Sigma_g)$, with $H$ the chart Hessian (of $R_K$ in local product-projector coordinates) and $\Sigma_g$ the gradient covariance at the product optimum, is that of the restricted one. Both are population quantities computed from $K$
(\suppsec{supp:first-order-crossing}). In expectation $D$ is $(1+1/N)$ times
the projector contrast of Figure~\ref{fig:mlst-structural-prior}a, so both
vanish at the same $N$; the $-1$ in $N^\star$ only reflects truncating this
product at order $1/N$ and is far below the expansion's resolution. The local
approximation does not guarantee finite-sample signs.
On the second generator (Section~\ref{subsec:mlst-prospective}) $c_{\mathcal F}$ is small
($\omega=c_{\mathcal F}/c_U=\yNineteenOmegaA$ and $\yNineteenOmegaB$, geometries A and B), so
$N^\star\approx(1-\omega)c_U/a$ is set mainly by the approximation cost and the unrestricted PCA constant,
a purely spectral quantity. Observed without derivation: $\omega$ is close to the ratio of free subspace
parameters, $\yNineteenParF/\yNineteenParU=\yNineteenParRatio$, the saving that motivates multilinear PCA \citep{hung2012multilinear}; on the first generator $\omega=\yFifteenOmegaLo$--$\yFifteenOmegaHi$ against $\yFifteenParF/\yFifteenParU=\yFifteenParRatio$.

On the first generator, by contrast, $N^\star$ was computed only after the sign changes were
measured. The
values are $5241$, $1221$ and $488$ at $\theta=0.12$, $0.25$ and $0.40$:
beyond the tested range where no crossing was seen, and inside the two
measured brackets (Figure~\ref{fig:mlst-structural-prior}a, dashed lines). At
$\theta=0.40$ it lies below the range where the expansion is justified
($N\approx1000$). On the factorial study's $\theta=0.25$ profile, every size but
$N=1250$, whose interval includes zero, has the sign $N^\star$ implies
(\supptab{tab:supp-y15-retrospective}).

\subsection{Metric by class}
\label{subsec:mlst-factorial}

In this factorial, the product restriction paid only under the noise metric.
It crosses the metric with the class on the same geometry under
separable coloured noise $\Sigma=\Sigma_t\otimes\Sigma_c$, with 24 seeds and
shared training records. The four arms are PCA
(isotropic, unrestricted), covariance-weighted PCA ($\Sigma^{-1}$,
unrestricted), multilinear PCA (isotropic, product) and NFPA ($\Sigma^{-1}$,
product), all fitted in measurement coordinates and scored in the common
metric $\Sigma^{-1}$.

The metric-by-class interaction was positive in all 24 cells ($+7.2$ to
$+10.4$). In the isotropic arm, a negative control, the product class lost
everywhere ($+3.7$ to $+12.2$). Under $\Sigma^{-1}$, which whitens the
separable noise exactly, the class contrast on new seeds agrees with
Figure~\ref{fig:mlst-structural-prior} (Table~\ref{tab:mlst-t25-factorial}).
At $\theta=0.40$ the sign changes between $N=400$ and $800$. At $\theta=0.25$
restriction wins through $N=1000$ and loses from $1600$, but the interval at
$1250$ includes zero, so no crossing is bracketed there. At $\theta=0$ and
$0.12$ no crossing occurs through $N=3200$. As fractions of the whitened clean-signal
energy $\operatorname{tr}K=206.6$, these $\Sigma^{-1}$ contrasts run from
$-3.1\%$ ($\theta=0$, $N=400$) to $+2.4\%$ ($\theta=0.40$, $N=3200$);
$\theta=0.25$, $N=3200$ gives $+0.69\%$ (\suppsec{supp:batch1-t25}).

\begin{table}[!htb]
\centering\small
\caption{Metric-by-class factorial: restricted-minus-unrestricted clean risk
under $\Sigma^{-1}$ and under $I$, and their difference, at the smallest and
largest training sizes. Negative class contrasts favour the product class;
intervals are simultaneous over the 864 contrasts (signs at all sizes: \supptab{tab:supp-t25-profiles}).}
\label{tab:mlst-t25-factorial}

\begin{tabular}{@{}rrlll@{}}
\toprule
$\theta$ & $N$ & Class contrast, $\Sigma^{-1}$ & Class contrast, $I$ & Interaction ($I$ minus $\Sigma^{-1}$) \\
\midrule
0 & 400 & $-$6.42 [$-$6.81, $-$6.02] & 3.74 [2.75, 4.73] & 10.16 [9.02, 11.30] \\
0 & 3200 & $-$0.88 [$-$0.93, $-$0.83] & 8.63 [8.26, 9.00] & 9.50 [9.14, 9.86] \\
0.12 & 400 & $-$5.87 [$-$6.16, $-$5.58] & 4.53 [3.35, 5.71] & 10.40 [9.24, 11.56] \\
0.12 & 3200 & $-$0.33 [$-$0.38, $-$0.29] & 9.17 [8.67, 9.67] & 9.51 [9.00, 10.01] \\
0.25 & 400 & $-$4.13 [$-$4.50, $-$3.76] & 5.69 [4.79, 6.59] & 9.82 [8.75, 10.88] \\
0.25 & 3200 & 1.43 [1.39, 1.46] & 10.48 [9.93, 11.02] & 9.05 [8.50, 9.60] \\
0.4 & 400 & $-$0.57 [$-$1.03, $-$0.10] & 6.96 [5.95, 7.97] & 7.52 [6.38, 8.67] \\
0.4 & 3200 & 4.89 [4.84, 4.93] & 12.17 [11.63, 12.72] & 7.29 [6.75, 7.83] \\
\bottomrule
\end{tabular}

\end{table}


\subsection{Prospective crossing and selection checks}
\label{subsec:mlst-prospective}

The prospective check fixed $N^\star$ before any confirmation data were drawn, on a second generator that differs from the first in
format, spectrum and the source of nonseparability.
Its records have $C=6$ channels and $T=64$ samples ($d=384$, $k=6$, $(k_c,k_t)=(2,3)$) in separable AR(1) noise. It imposes a power-law ($1/i$)
spectrum with gap 2, and its top-$k$ eigenspace is spanned by three double-exponential pulse shapes on two channel patterns, each pulse
delayed by $\varphi$ samples per channel step. At $\varphi=0$ the span is a product; geometries A and B have $\varphi=0.12$ and $0.20$.
From the true $K$ and $\Sigma$ and the best of 64 product restarts, their $N^\star\approx2917$ and $\approx1208$
(\supptab{tab:supp-y19-constants}) were committed under a repository tag with a self-recorded time; a later OpenTimestamps Bitcoin attestation postdates the run start (\suppsec{supp:y19-prospective}).
Each geometry was then fitted at $N^\star/4$, $N^\star/2$, $N^\star$, $2N^\star$ and $4N^\star$ (24 paired seeds; Bonferroni
Student-$t$ intervals simultaneous over the 20 contrasts).

\begin{figure}[!htbp]
\centering
\includegraphics[width=\textwidth]{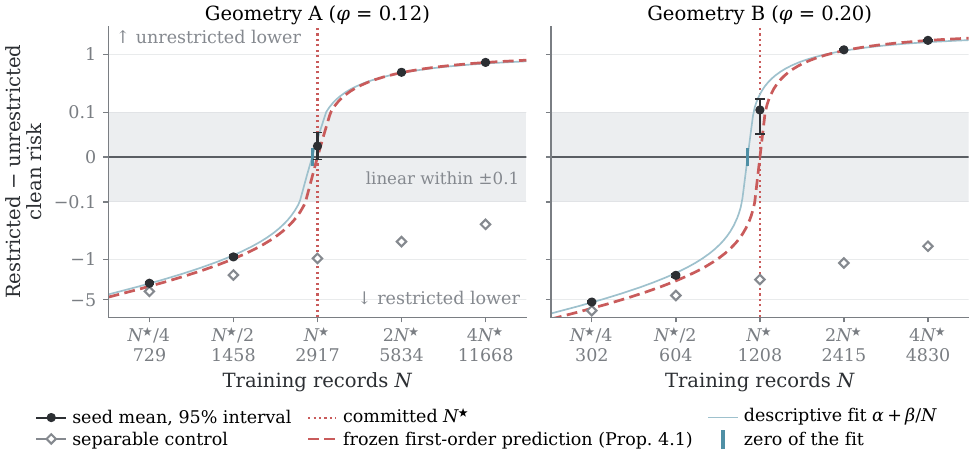}
\caption{Prospective check on the second generator: restricted-minus-unrestricted clean risk against $N$; means with
simultaneous 95\% intervals over the \yNineteenContrasts{} contrasts. $N^\star$ and the first-order prediction were fixed before
the run; the descriptive fit puts the zero \yNineteenFitGapA\% (A) and \yNineteenFitGapB\% (B) below~$N^\star$.}
\label{fig:mlst-y19-prospective}
\end{figure}

\paragraph{Result (prespecified criterion).}
Both geometries met the criterion (Figure~\ref{fig:mlst-y19-prospective}): restriction must win (decided negative contrast) at the two
smaller sizes and lose (decided positive) at the two larger ones, with the $N^\star$ cell unconstrained. Geometry A follows $-\,-\,?\,+\,+$ ($?$: interval includes zero) and geometry B $-\,-\,+\,+\,+$, and all 10 separable-control
cells are negative. The criterion thus places the zero between $N^\star/2$ and $2N^\star$; a prespecified descriptive fit (no pass or fail criterion) locates it: least-squares fits of
$\alpha+\beta/N$ to each geometry's five means cross zero at $2792$ and $1091$,
4\% and 10\% below the predictions. The fitted intercepts, $0.922$ and $2.125$,
are close to the best-found approximation costs $0.973$ and $2.347$, and a fit over all
20 cells recovers $c_U$ to 0.5\% ($3083$ against $3097$). As $c_{\mathcal F}$ is small
(Section~\ref{subsec:mlst-structural-prior}), the test resolves neither $c_{\mathcal F}$ separately nor the zero's exact location. With the certificate in place of the best-found cost, the $N^\star$ intervals' upper ends, $10\,905$ and $4573$, would have put restriction ahead at $5834$ (A) and $1208$ (B) records, where it lost; only B's cell ($1208<4573/2$) falls where the criterion applies. The fitted slopes are 9\% and 18\% shallower than predicted. The oracle metric,
imposed spectrum and best-found optimum limit interpretation. All 62 optimization-limited records are included, and excluding them post hoc
leaves every sign unchanged (\supptab{tab:supp-y19-sensitivity}).

\paragraph{Size of the gain (post hoc).}
Restriction removed \seRelAQuarter\% (A) and \seRelBQuarter\% (B) of the unrestricted estimation error at $N^\star/4$, and \seRelAHalf\% and \seRelBHalf\% at $N^\star/2$, measured as the share $-D/\bar e_U$ with $\bar e_U$ the seed mean of $\excU$ in Proposition~\ref{prop:mlst-risk-decomposition}. At $N^\star/4$ the fitted unrestricted law estimates that an unrestricted learner would need about \seFactorAQuarter{} (A) and \seFactorBQuarter{} (B) times as many records to match restriction. Evaluated after the run, using only the constants fixed before it, the first-order form $(1-\omega)(1-N/(N^\star+1))$ predicts \seRelPredAQuarter\% for a design budget of \seNAQuarter{} records in geometry A (\seRelAQuarter\% observed). Across all tested sizes it overstates the nonseparable shares by up to \seDevMaxGTwo{} percentage points. This agreement follows from the same expansion as $N^\star$ and is not an independent test (seed-bootstrap intervals in \suppsec{supp:sample-equivalence}).

\paragraph{Selection checks (prespecified).}
Two checks ran on the fixed-spectrum generator (\suppsec{supp:zc-baselines}). In all 4
restriction-win cells named in the protocol, the pre-fit $N^\star$ rule and cross-validation chose the product class for every seed, so the criterion (no decided
contrast favouring cross-validation) was met trivially: agreement without an advantage of the rule. A Kronecker-shrinkage baseline (SHR: rank-$k$ PCA of the whitened sample second moment
shrunk toward its nearest Kronecker product, weight chosen by cross-validation) was compared with the better of NFPA and
EMPCA (the better hard class). Its criterion, that no decided cell favour the better hard class, was not met: 42 cells favoured SHR,
28 the hard class and 2 were undecided. SHR won every cell at $\theta\ge0.25$ and lost every
separable-control cell; at $\theta=0.12$ it mostly won under the oracle metric and mostly lost under estimated ones (Table~\ref{tab:mlst-shr}).
All records were kept (6 optimization-limited full fits; 17 with a nonstationary selected cross-validation fold).

\paragraph{Hard and soft structure.}
SHR is not a relaxation of NFPA: its full-shrinkage eigenvectors need not form a $k_c\times k_t$ grid.
Read post hoc (\suppsec{supp:shr-map}), the risk-optimal oracle-metric weight fell as $N$ grew at every $\theta>0$
and tracked the scale of $N^\star$: against $N/N^\star$ the three nonseparable geometries lie within one 0.1 grid step of one curve where they overlap.
Wherever SHR lost, no weight on its path beat the better hard class. On this generator the split between hard and soft
structure is consistent with an approximation--estimation balance; it neither proves that balance nor shows shrinkage to be superior.

\begin{table}[!htbp]
\centering\small
\caption{Selection-check contrasts: mean SHR minus the better of NFPA and EMPCA, by $\theta$ and fitting metric (rows) and $N$
(columns); negative favours SHR. All intervals exclude zero except the 2 marked $^{\circ}$ (other estimated-metric rows and the
intervals: \supptab{tab:supp-zc-baselines}).}
\label{tab:mlst-shr}
\begin{tabular}{@{}rlrrrrrr@{}}
\toprule
$\theta$ & Metric & 400 & 800 & 1000 & 1250 & 1600 & 3200 \\
\midrule
0 & $\Sigma^{-1}$ & $0.059$ & $0.037$ & $0.034$ & $0.028$ & $0.027$ & $0.023$ \\
0.12 & $\Sigma^{-1}$ & $0.033$$^{\circ}$ & $-0.046$ & $-0.062$ & $-0.081$ & $-0.113$ & $-0.204$ \\
0.12 & Kron., $m=256$ & $0.427$ & $0.304$ & $0.247$ & $0.193$ & $0.160$ & $-0.014$$^{\circ}$ \\
0.12 & Kron., $m=1024$ & $0.308$ & $0.204$ & $0.166$ & $0.114$ & $0.080$ & $-0.060$ \\
0.25 & $\Sigma^{-1}$ & $-0.515$ & $-0.910$ & $-1.018$ & $-1.045$ & $-0.709$ & $-0.232$ \\
0.4 & $\Sigma^{-1}$ & $-2.568$ & $-1.172$ & $-0.820$ & $-0.598$ & $-0.367$ & $-0.113$ \\
\bottomrule
\end{tabular}

\end{table}

\ifgatedevidence
\input{gated_aliases}
\input{07b_separable_evidence}
\fi

\section{Covariance estimation and representation error}
\label{subsec:mlst-local}

In practice $\Sigma$ is estimated from finite calibration data. A local
expansion says which covariance errors move the learned subspace (those
coupling retained and discarded directions;
\suppprop{prop:mlst-local-displacement}), but it needs a scaled covariance
error $\eta\le1/10$, and none of the $3456$ estimates of
Section~\ref{subsec:mlst-t25} met this (median $\eta$ $3.0$ Kronecker, $6.8$
full, at $m=1024$; \suppsec{supp:batch1-t25}). The calibration results below
are therefore empirical. Maps fitted under an estimate are generally oblique
in true-whitened coordinates; the risk accounting for them is in
\suppsec{supp:oblique-risk}.

\paragraph{Restriction under estimated covariance.}
\label{subsec:mlst-t25}

\begin{figure}[!htb]
\centering
\includegraphics[width=\textwidth]{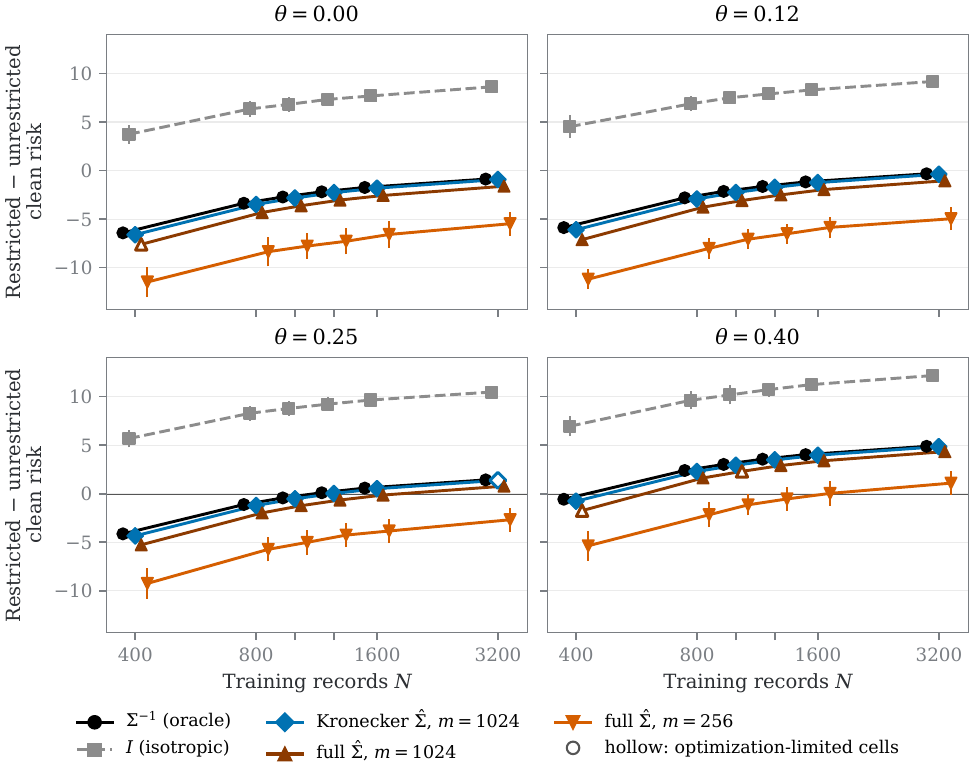}
\caption{Restricted-minus-unrestricted clean risk in the common metric
$\Sigma^{-1}$ against training size, by geometry and fitting metric (24 seeds;
simultaneous intervals over 864 contrasts; points offset
horizontally; $m=64$ and Kronecker $m=256$, not plotted; signs in \supptab{tab:supp-t25-profiles}). Hollow markers: an optimization-limited cell.}
\label{fig:mlst-t25-interaction}
\end{figure}

In simulation, finite calibration tilted the comparison toward restriction,
less as calibration grew. The factorial of
Section~\ref{subsec:mlst-factorial} also fits every arm with an estimated
metric $\hat\Sigma(m)^{-1}$: a full sample covariance or a separable Kronecker
moment estimate from $m\in\{64,256,1024\}$ independent noise records, each with
the fixed shrinkage $A\mapsto0.9A+0.1(\operatorname{tr}A/\dim A)I$ (factor-wise
for the Kronecker factors). The interaction contrast
is the class contrast under $\hat\Sigma(m)^{-1}$ minus that under
$\Sigma^{-1}$; negative values mean that finite calibration favours
restriction (Figure~\ref{fig:mlst-t25-interaction}).

The interaction was negative in all 24 cells for the full estimator at
$m=256$ ($-5.3$ to $-3.8$) and $m=1024$ ($-1.24$ to $-0.55$), and for the
Kronecker estimator at every $m$ ($-0.47$ to $-0.04$). At full $m=64$ every
interval included zero, with optimization-limited fits in 21 cells. From
$m=256$ to $1024$ the full-estimate class contrast rose in all 24 cells, back
toward the oracle comparison, so the shift reflects calibration error; it was
smaller under the Kronecker estimate. The
estimated metrics also raised clean risk in both classes (the full estimate at
$m=256$ by $9.2$--$15.2$ units), so a shift toward restriction is not a gain
over oracle-metric fits (penalties, persistence and flags:
\suppsec{supp:moved-t25-detail}).

With nonseparable noise (a shared narrowband line coupled into every channel;
24 new seeds), all four restriction--calibration interactions were again
negative at every setting (\supptab{tab:supp-t25ns-2}; details and limits in
\suppsec{supp:moved-t25ns-detail}).

\section{Application evidence and boundaries}
\label{sec:mlst-instruments}
\subsection{Four different targets}
\label{subsec:mlst-instrument-table}

The single-channel CRESST data below test only the noise metric; the
restriction is tested on multichannel MEG noise
(Section~\ref{sec:mlst-meg-slot}). Table~\ref{tab:mlst-evidence-map} separates
four targets from noise calibration. On seven CRESST-II/III run/channel pairs
with $19\,335$ held-out pulses
\citep{angloher2025cresstpulshape,angloher2023datacleaning}, rank-6 EMPCA
lowered the held-out weighted residual relative to PCA in every channel. The
prespecified summary is the pooled reduction $17.8\%$, defined as
\begin{equation}
1-\frac{\sum_j n_j\,\bar R^{\mathrm{EMPCA}}_j}{\sum_j n_j\,\bar R^{\mathrm{PCA}}_j},
\label{eq:mlst-pooled-reduction}
\end{equation}
with $n_j$ held-out pulses and mean residual $\bar R_j$ in channel $j$; the equal-channel mean, $21.6\%$, was added afterwards. Both are residual differences under an assumed covariance, without amplitude
validation (between-run sensitivity: \suppsec{subsec:mlst-cresst}).

\begin{table}[!htbp]
\centering\small
\caption{Evidence by target. Support is model-conditional.}
\label{tab:mlst-evidence-map}
\setlength{\tabcolsep}{2pt}
\begin{tabular}{@{}>{\raggedright\arraybackslash}p{0.20\linewidth}*{5}{>{\raggedright\arraybackslash}p{0.148\linewidth}}@{}}
\toprule
Dataset & Observed residual & Clean-signal risk & Representation geometry & Pulse-area readout & Noise-model calibration \\
\midrule
Simulator & supported & supported & supported & untested & exact \\
CRESST & supported & untested & untested & untested & unvalidated \\
CRESST injections & descriptive & descriptive & untested & 4/8 supported & unvalidated \\
MEG injections & untested & separable: held; crossing: inconclusive; isotropic: failed & untested & untested & predicted shift: failed \\
\bottomrule
\end{tabular}
\end{table}

\subsection{CRESST: paired injections into measured noise}
\label{subsec:mlst-cresst-injection}

Pulses were injected into measured CRESST noise, each record was
reconstructed by generalized least squares (GLS) on the covariance-weighted
learned subspace (weighted-GLS) and on the unweighted PCA subspace (PCA-GLS),
and a fixed functional read the pulse area. The 14 selected channels come from one run, and all
training channels had been inspected before, so this is a replication. Of the
eight channels with simultaneous intervals, weighted-GLS lowered pulse-area MSE in four
(intervals below zero), four intervals contained zero, and none favoured
PCA-GLS. The other six are descriptive, as is common-metric clean risk, lower under
weighted-GLS in 10 of 14 channels (two by under 0.2\%), but not
in channel 47, one of the four with intervals below zero. A direct filter
(optimal filter, mean template, reference-record covariance) beat weighted-GLS in
four channels (protocol and channel table: \suppsec{supp:batch1-u2}).

\providecommand{\megSlotDevSubjects}{4}
\providecommand{\megSlotGFourRange}{0.1340--0.2676}
\providecommand{\megSlotGFiveRange}{1.0251--1.0584}
\providecommand{\megSlotMarginalExcessRange}{0.2967--0.7919}
\providecommand{\megSlotRTwoBand}{1.50--2.45}
\providecommand{\megSlotRTwoControlClaims}{35/35}
\providecommand{\megSlotRTwoSubjects}{4}
\providecommand{\megSlotRTwoPassed}{2}
\providecommand{\megSlotRTwoRequired}{3}
\providecommand{\megSlotRTwoGThreeFirstWindow}{two}
\providecommand{\megSlotRTwoGTwoDrift}{one}
\providecommand{\megSlotRTwoGFourRange}{0.0963--0.1277}
\providecommand{\megSlotRTwoGFiveRange}{1.0212--1.1128}

\subsection{Multichannel measured noise (MEG)}
\label{sec:mlst-meg-slot}

A first restriction test on multichannel MEG noise (OpenNeuro ds000117) stopped twice at its noise and stimulus-response checks (\suppsec{supp:meg-slot}).

A second test, preregistered on the Open Science Framework (OSF; \suppsec{supp:hcp-rnoise}), injected
synthetic two-source signals into 12-channel ($d=72$) Human Connectome Project
(HCP) empty-room MEG noise \citep{vanessen2013wuminn,larsonprior2013meg}.
Like that of other MEG noise \citep{bijma2005spatiotemporal}, its covariance is not a Kronecker product, which is the common spatiotemporal MEG and EEG noise model \citep{demunck2002estimating,rosa2015three}. The product class was imposed in measurement coordinates. As the \emph{reference covariance} $S_{\mathrm{ref}}$, estimated from separate reference windows, is not separable, the certificate was the metric-corrected lower bound
\[
B^\dagger=\lambda_{\min}\bigl(\Sigma_K^{1/2}S_{\mathrm{ref}}^{-1}\Sigma_K^{1/2}\bigr)\,B_{\mathrm{cert}}\bigl(\Sigma_K^{-1/2}R_s\Sigma_K^{-1/2}\bigr),
\]
with $R_s$ the clean-signal second moment and $\Sigma_K$ the flip-flop Kronecker maximum-likelihood fit to $S_{\mathrm{ref}}$ \citep{dutilleul1999mle,franks2026near}. Here $N^\star$ is the same first-order expression evaluated numerically for that class, outside the setting of Proposition~\ref{prop:mlst-first-order-crossing}. On each date the tilt $\theta$ between the two sources' temporal subspaces was chosen so that $N^\star=\hcpCNstarA$ (HCP geometry A) or \hcpCNstarB{} (HCP geometry B), below $N\approx1000$, under which the expansion is not justified on the first generator. The predictions were fixed before any fit. After a pilot found the 12-date design underpowered, all
\hcpCEligible{} eligible dates were chosen before any confirmation sample was read; \hcpCIncluded{} passed the noise-stationarity checks and the rest were nonstationary.
Table~\ref{tab:mlst-hcp-readings} lists the readings.

\begin{table}[!htbp]
\centering\small
\caption{Preregistered HCP readings and outcomes.}
\label{tab:mlst-hcp-readings}
\begin{tabular}{@{}>{\raggedright\arraybackslash}p{0.50\linewidth}l>{\raggedright\arraybackslash}p{0.34\linewidth}@{}}
\toprule
Reading & Outcome & Evidence \\
\midrule
Certificate grows with the tilt (consistency check) & held & every date \\
Crossing inside the certificate's $N^\star$ interval & no claim & interval within the grid on \hcpCInRangeA{} (A), \hcpCInRangeB{} (B) of \hcpCIncluded{} dates \\
Product class never loses for separable signals (reference metric) & held & won at every size and date \\
From simulation: estimated covariances favour restriction & failed & no shift detected \\
From simulation: no product-class win without noise weighting & failed & won in \hcpCIsoNegative{} of 15 cells \\
\bottomrule
\end{tabular}
\end{table}

Descriptive, not a registered reading (crossing still inconclusive):
within the protocol's interval family, reference-contrast intervals lay below
zero through the $N^\star$ fixed in advance and above zero from $2N^\star$ in both
geometries; per-date means: negative at $N^\star$ on \hcpCANegAtNstar{} (A) and
\hcpCBNegAtNstar{} (B) of \hcpCIncluded{} dates, positive at $2N^\star$ on
\hcpCAPosAtTwo{} and \hcpCBPosAtTwo{}. Of \hcpCFitsTotal{} selected product fits, \hcpCOptLimited{} carry the optimization-limited flag, mostly line-search or iteration-limit stops, so contrasts compare best-found fits, which are not certified class optima; a later stronger-optimizer refit changed none of the \xoptFamilySize{} family decisions.

\section{Discussion and limitations}
\label{sec:mlst-discussion}
\label{sec:mlst-limitations}

\paragraph{What the results support.}
With known $K$ and $\Sigma$, restriction paid below the predicted crossing. On the
$d=256$ generator, it paid through 400 and 1000 records ($\theta=0.40$, $0.25$; sign changes by 800 and 1250)
and through at least 3200 for the nearly separable geometry; the match of these sizes to $N^\star$ and the gain below are post hoc. At $N=400$ restriction removed \seRelThetaTwentyFiveFourHundred\% ($\theta=0.25$) and \seRelThetaZeroFourHundred\% ($\theta=0$) of unrestricted error (\suppsec{supp:sample-equivalence}). No crossing was seen over the tested range at $\theta=0.12$, where contrast scaling failed: an observed absence, not an unresolved bracket. We do not pool generators or claim a general crossover law. Transfer to real pulse shapes, and any gain in amplitude or energy resolution, is unmeasured.

\paragraph{What $N^\star$ is for.}
\emph{Before data taking}, a simulator and noise model supply $K$ and $\Sigma$, hence the certificate, $a$, $c_U$, $c_{\mathcal F}$ and $N^\star$: a design-stage forecast, from an expansion justified from about $N\approx1000$ on the first generator, that can inform the training-set budget. \emph{With training records}, a plug-in $\widehat N^\star$ chooses the product class below it and the unrestricted class above it (gain: Section~\ref{subsec:mlst-prospective}). The bias-corrected plug-in overestimated $N^\star$ at every size; its factor-two accuracy, which a reliable choice away from the crossing needs, held at and above the crossing under the oracle metric and degraded with estimated covariances (\suppsec{supp:e2xplus}). \emph{Compared with empirical selection}, on the first generator, cross-validation agreed trivially with the pre-fit rule (population $N^\star$) in all four restriction-win comparisons of the selection check. On that generator, Kronecker shrinkage beat the better hard class at strongly nonseparable optima at every tested $N$, including $N=400<N^\star/2$ at $\theta=0.25$. Post hoc, its risk-optimal weight tracked the scale of $N^\star$ (Section~\ref{subsec:mlst-prospective}). $N^\star$ thus marks a scale, not a point at which to switch to the hard class. Neither the certificate nor $N^\star$ replaces empirical selection.

\paragraph{What the theory needs.}
The decomposition is stated in true-whitened coordinates, which
preserve the physical channel-by-time product only for separable noise. The
certificate needs the clean second moment (or a proxy with its own
uncertainty), a positive gap and an exact rank-$k$ projector; a numerically
small bound is not an exact zero. Every controlled certificate and $N^\star$
uses the population $K$, the true $\Sigma$ and a best-found product optimum;
with the certificate in place of that optimum, $N^\star$ is fixed only within
a factor of \certFactorFirst{} (first generator) to \certFactorSecond{} (second).
In a prespecified reading for the first generator at $\theta=0.25$ (one of the protocol's two headline geometries, partly anticipated by a design pilot), the certificate, computed from the training records against an oracle-calibrated null, flagged nonseparability from $N=800$ records, before the crossing. From the same $N$, the bias-corrected plug-in $N^\star$ was within a factor of two. For the other headline geometry (geometry A of the second generator) the two sizes were 1600 and 2917, the latter the predicted crossing. With estimated covariances the result degraded.
In the same check the naive plug-in $N^\star$ was biased low. Restart agreement does not certify
a global optimum, so optimization error remains part of the fitted excess
risk. The covariance expansion needs a supplied SPD covariance and a positive
gap and was confirmed only for the tested spectra and perturbations inside its
local domain (\suppsec{supp:moved-advisor}).

\paragraph{Calibration result.}
In simulation, estimated covariances shifted the comparison toward
restriction, more so for the higher-error full estimator. This shift comes from
one generator and from estimates outside the expansion's local domain; its size
is not predicted, and no shift was detected on MEG noise
(Section~\ref{sec:mlst-meg-slot}). The CRESST stationary estimator was not in
this factorial; in displacement checks it was more accurate than the sample covariance (Tables~\supptabnum{tab:supp-t19s}
and~\supptabnum{tab:supp-u1-calibration}).

\paragraph{Scale and scope.}
The restriction and calibration studies use $d=256$ ($C=8$, $T=32$), $d=384$
in the prospective check and $d=72$ on MEG noise, with $N\le11\,668$. Neither crossing nor
calibration-shift scaling with $d$ is measured.
Subspace classes presume trigger-aligned or shift-limited pulses: arrival-time
variation spreads one pulse shape over many dimensions
\citep[\S5.1.2]{buchanan2026principles}.

\subsection{Instrument and distributional scope}
On measured multichannel noise the restriction is tested only with synthetic
signals and on the half of HCP dates passing the stationarity checks; separability of real
signal classes remains untested; confirmation needs real signals and a
training grid covering the certificate's $N^\star$ interval. Gravitational-wave strain (GWOSC) and dark-matter-search time series (TIDMAD) mark further boundaries
(\suppsec{supp:moved-advisor}).

Seven CRESST channels from two runs do not identify between-run uncertainty; the paired injection study uses one run,
previously inspected channels, one injection family and voltage-equivalent units,
so does not establish energy resolution. 

The projection identities and fixed-affine risk accounting concern second moments;
Gaussianity enters only the likelihood, Fisher and Cram\'er--Rao readings
\citep{bal2026triality} (\suppsec{supp:cumulant-scope}). Post-whitening Mardia kurtosis exceeded the independent-Gaussian
scale in all seven CRESST test channels, so those readings are not assumed; values
and the caveat on accidental pulses in noise triggers are in \suppsec{supp:batch1-t24d}.

\subsection{Implications for learned reconstruction}
\label{subsec:mlst-architecture-neutral}
Noise-isometry invariance
forces any quadratic residual-loss metric to be proportional to $\Sigma^{-1}$,
independently of architecture
(\suppthm{thm:symmetry-axiomatic}); restriction cost and covariance-error
sensitivity also arise for nonlinear reconstructors, though linear results do not
transfer automatically. A $\Sigma^{-1}$-weighted loss lowered whitened clean risk
for deep linear and SiLU autoencoders; the SiLU risk exceeded the tied linear one
at every size (\supptab{tab:supp-x3}). Nonlinear checks are limited to their generator and training recipe; energy resolution
and detection sensitivity are unmeasured.

\ack{This research has made use of data or software obtained from the Gravitational
Wave Open Science Center (gwosc.org), a service of the LIGO Scientific
Collaboration, the Virgo Collaboration, and KAGRA.  This material is based upon
work supported by NSF's LIGO Laboratory which is a major facility fully funded
by the National Science Foundation, as well as the Science and Technology
Facilities Council (STFC) of the United Kingdom, the Max-Planck-Society (MPS),
and the State of Niedersachsen/Germany for support of the construction of
Advanced LIGO and construction and operation of the GEO600 detector.
Additional support for Advanced LIGO was provided by the Australian Research
Council.  Virgo is funded, through the European Gravitational Observatory
(EGO), by the French Centre National de Recherche Scientifique (CNRS), the
Italian Istituto Nazionale di Fisica Nucleare (INFN) and the Dutch Nikhef,
with contributions by institutions from Belgium, Germany, Greece, Hungary,
Ireland, Japan, Monaco, Poland, Portugal, Spain.  KAGRA is supported by
Ministry of Education, Culture, Sports, Science and Technology (MEXT), Japan
Society for the Promotion of Science (JSPS) in Japan; National Research
Foundation (NRF) and Ministry of Science and ICT (MSIT) in Korea; Academia
Sinica (AS) and National Science and Technology Council (NSTC) in Taiwan.
Data were provided by the Human Connectome Project, WU-Minn Consortium
(Principal Investigators: David Van Essen and Kamil Ugurbil; 1U54MH091657),
funded by the 16 NIH Institutes and Centers that support the NIH Blueprint for
Neuroscience Research; and by the McDonnell Center for Systems Neuroscience at
Washington University.

\paragraph{Use of generative AI.}
D.W. designed the study, wrote the protocols and instructions under which all
experiments ran and made every decision of the registered HCP test; both authors take full
responsibility for the content of this publication. Reported values are regenerated
from the stored records by scripted checks, which D.W. inspected, and D.W. checked
every cited reference against its original source. In further checks directed by
D.W., two AI models working from the written definitions, without the project's
implementation (a DeepSeek model and Claude Fable~5.2), each reproduced the
unrestricted constant of both generators, the certificate of the second generator
and the \yNineteenContrasts{} prospective-check intervals and decisions. In the same checks, the published deposit verified in a clean copy, and one registered cell, re-run from the public
code release, reproduced the stored values exactly. Generative AI contributed
materially to the research and the writing. Claude Opus~5.5 (Anthropic): planning,
drafting and revising text, implementing and running analyses, internal review.
GPT-6.1 (OpenAI), DeepSeek~v4.1 and v4.1~Flash: executing experiment code and
reductions under D.W.'s written protocols, with stages reviewed in separate sessions
except where \suppsec{supp:ai-provenance} notes otherwise. Claude Fable~5.1 and 5.2
and GPT-6: planning, review, revising text and Figure~\ref{fig:mlst-signal-template}. Roles by stage, prompts and review records are in \suppsec{supp:ai-provenance} and the deposited record. No AI tool is an author.}

\funding{This work was supported by the Alexander von Humboldt Foundation
in the framework of the Alexander von Humboldt Professorship endowed by the Federal Ministry of Research, Technology and Space.}

\section*{Conflict of interest}
The authors declare no competing interests.

\section*{Data and code availability}
\phantomsection\label{sec:mlst-availability}

\paragraph{Input data.}
The instrument results use public datasets only, without modification; no internal or unreleased
detector data or noise budget is used, and the controlled studies are
simulations generated from the recorded configurations. The CRESST pulse-shape
release \citep{angloher2025cresstpulshape} is hosted by the ORIGINS Dark
Matter Data Center; the collaboration asks that it and
Ref.~\citep{angloher2023datacleaning} be cited. The GWOSC strain is the O1
bulk release \citep{gwoscgw150914,abbott2021opendata}, CC~BY~4.0, acknowledged
above; the TIDMAD data are the public release under CC~BY~4.0
\citep{fry2024tidmad}.
The MEG noise recordings are OpenNeuro ds000117, snapshot 2.0.0, released under CC0, described by Wakeman and Henson~\citep{wakeman2015multisubject} and identified by the snapshot DOI~\citep{openneurods000117v200}; the qualification results obtained on these data are reported in the supplement.

The HCP recordings are WU-Minn HCP Open Access data
\citep{vanessen2013wuminn,larsonprior2013meg}, used under its data use terms;
the registration of that test (19~October 2026) is public at
\url{https://osf.io/n2rcu/}.

\paragraph{Code and derived evidence.}
The analysis code is public at
\url{https://github.com/dowlingwong/noise-weighted-subspace-reconstruction}
and archived at \url{https://doi.org/10.5281/zenodo.24295318}.
The code and the derived evidence are deposited at
\url{https://doi.org/10.5281/zenodo.24485343} (912 files, 156.0\,MB, assembled by
\nolinkurl{scripts/make_submission_bundle.py}) with a checksummed
file manifest, a map from each reported value to its source file, a
provenance record, the registration packages with their timestamp proofs, and an Extended technical record
(\nolinkurl{extended_record.pdf}) holding the development history, full study
records, chronology and derivation detail. Outputs of the HCP run, which derive from HCP data, are
deposited at \url{https://doi.org/10.5281/zenodo.24295070} with access under the HCP data use terms.
One study, the separable-class probe at $C=8$, $T=256$, is outside the scope of this version;
its source and summary files are in the deposit, but no claim, figure or number here depends on them.

\paragraph{How claims map to evidence.}
Every quantitative claim is listed in the accompanying claim-to-evidence table
with its assumption, dataset and split, output field, code revision, source
path and limitation, checked by \nolinkurl{scripts/validate_claim_table.py}.
The Extended technical record lists the archive identifiers, run commits and
manifest digests, the commands that re-verify them and the configuration
inventory; the files themselves are in the deposit. Two gaps are disclosed: the original run output files of the
fixed-spectrum and covariance-sensitivity studies (\suppsec{supp:successor}),
an 859\,MB archive whose SHA-256 is recorded in the deposit's provenance record, are not
available for this version, so their figures and tables rest on retained, checksummed
reductions (regenerating the fixed-spectrum study from protocol and seeds
reproduced every reported mean, interval, sign and bracket exactly); and \suppsec{supp:enl} lists material missing from the stored
records of the nonlinear comparison.

\appendix
\section{Proof of the restriction certificate}
\label{app:main-proofs}

Other proofs, constants and evidence tables are in the supplement.

\subsection{Restriction cost of the product class}
\label{app:main-restriction}

\begin{proof}[Proof of Proposition~\ref{prop:mlst-risk-decomposition}]
The identity \eqref{eq:mlst-risk-decomposition} telescopes.  In it $a\ge0$
because $\mathcal F$ is a subset of the rank-$k$ orthogonal projectors and
$P^{\star}_U$ minimizes $R_K$ over all of them, by Ky~Fan's maximum principle
$\operatorname{tr}(PK)\le\sum_{i\le k}\lambda_i(K)$
\citep{kyfan1949,bhatia1997matrix}; and $\excF,\excU\ge0$ by the
definition of the two optima.

\emph{First inequality of \eqref{eq:mlst-restriction-bound}.}  This is the
curvature lemma of Vu and Lei \citep[Lemma~4.2]{vulei2013}, which holds for any
rank-$k$ orthogonal projector; we reproduce its two-line proof.  Let
$v_1,v_2,\dots$ be eigenvectors of $K$ in decreasing
order of eigenvalue and put $w_i=v_i^{\dagger}P_Fv_i\in[0,1]$, so that
$\sum_iw_i=\operatorname{tr}P_F=k$ and
$\operatorname{tr}(P_FK)=\sum_i\lambda_i(K)w_i$.  Then
\begin{align*}
\operatorname{tr}(P_FK)
&\le\sum_{i\le k}\lambda_i(K)w_i+\lambda_{k+1}(K)\sum_{i>k}w_i
 =\sum_{i\le k}\lambda_i(K)-\sum_{i\le k}\bigl(\lambda_i(K)-\lambda_{k+1}(K)\bigr)(1-w_i)\\
&\le\operatorname{tr}(P^{\star}_UK)-\Delta_k\sum_{i\le k}(1-w_i),
\end{align*}
using $\sum_{i>k}w_i=k-\sum_{i\le k}w_i$ in the first step and
$\lambda_i(K)-\lambda_{k+1}(K)\ge\Delta_k$ for $i\le k$ in the second.  Since
$\sum_{i\le k}(1-w_i)=k-\operatorname{tr}(P_FP^{\star}_U)$, subtracting from
$\operatorname{tr}K$ gives
$R_K(P_F)-R_K(P^{\star}_U)\ge\Delta_k(k-\operatorname{tr}(P_FP^{\star}_U))$.

\emph{Second inequality of \eqref{eq:mlst-restriction-bound}.}  For
$P_F=P_t\otimes P_c$ we have $P_F\preceq I\otimes P_c$ and
$P_F\preceq P_t\otimes I$ in the Loewner order, by monotonicity of the Kronecker
product on positive semidefinite factors \citep[Ch.~4]{horn1991topics}.  With
$P^{\star}_U\succeq0$ this gives
$\operatorname{tr}(P_FP^{\star}_U)\le\operatorname{tr}\bigl((I\otimes P_c)P^{\star}_U\bigr)
=\operatorname{tr}(P_cM_c)$, the last step being the defining property of the
partial trace $M_c=\operatorname{tr}_tP^{\star}_U$
\citep[\S2.4.3]{nielsen2010quantum}, a positive semidefinite $C\times C$ matrix
of trace $k$.  Over rank-$k_c$ projectors $\operatorname{tr}(P_cM_c)$ is at most
the sum of the $k_c$ largest eigenvalues of $M_c$, by Ky~Fan again; the same
argument in the other factor gives
$\operatorname{tr}(P_FP^{\star}_U)\le\sum_{i\le k_t}\lambda_i(M_t)$, and
$\operatorname{tr}(P_FP^{\star}_U)\le\operatorname{tr}P_F=k$ is the remaining
cap, never binding because each factor sum is at most $k$.

\emph{Degenerate case.}  If $\Delta_k>0$ and $a=0$ then some $P_F\in\mathcal F$
attains $R_K(P^{\star}_U)$, so $\operatorname{tr}(P_FP^{\star}_U)=k$ by the
first inequality, and two rank-$k$ orthogonal projectors with trace-inner-product
$k$ are equal; conversely $P^{\star}_U\in\mathcal F$ gives $a=0$ directly.
\end{proof}

\begin{proposition}[When the computable bound vanishes]
\label{prop:main-zero-bound}
Let $\Delta_k>0$, let $P^{\star}_U$ be an exact rank-$k$ orthogonal projector
with $k=k_ck_t$, and write $s_c=\sum_{i\le k_c}\lambda_i(M_c)$,
$s_t=\sum_{i\le k_t}\lambda_i(M_t)$ and
$B_{\mathrm{cert}}=\Delta_k\bigl(k-\min\{k,s_c,s_t\}\bigr)$.  Then
\[
    B_{\mathrm{cert}}=0
    \iff s_c=s_t=k
    \iff P^{\star}_U\in\mathcal F
    \iff a=0 .
\]
\end{proposition}

\begin{proof}
$M_c$ and $M_t$ are positive semidefinite of trace $k$, so $s_c,s_t\le k$ and
$B_{\mathrm{cert}}=0$ iff $\min\{k,s_c,s_t\}=k$, i.e.\ iff \emph{both} sums attain $k$; this is
where saturation of a single factor is not enough: $s_c=k$ with $s_t<k$ leaves
$B_{\mathrm{cert}}=\Delta_k(k-s_t)>0$.

Suppose $s_c=s_t=k$.  Then the eigenvalues of $M_c$ outside its top $k_c$ sum to
$\operatorname{tr}M_c-s_c=0$ and, being non-negative, all vanish, so
$\operatorname{rank}M_c\le k_c$; likewise $\operatorname{rank}M_t\le k_t$.  Put
$\mathcal S_c=\operatorname{range}M_c$ and $\mathcal S_t=\operatorname{range}M_t$.
Write $P^{\star}_U=\sum_{i\le k}\operatorname{vec}(V_i)\operatorname{vec}(V_i)^{\dagger}$
for an orthonormal basis $\{\operatorname{vec}(V_i)\}$ of its range, so that
$M_c=\sum_iV_iV_i^{\dagger}$ and $M_t=\sum_i(V_i^{\dagger}V_i)^{T}$
(\suppsec{app:main-basis-tensor}).  For $u\perp\mathcal S_c$,
$0=u^{\dagger}M_cu=\sum_i\|V_i^{\dagger}u\|^{2}$, so every $V_i$ has column space
inside $\mathcal S_c$; and for $w\perp\mathcal S_t$,
$0=w^{\dagger}M_tw=\sum_i\|V_i\bar w\|^{2}$, so $\bar w\in\ker V_i$ for every
$i$, which puts $\operatorname{range}(V_i^{\dagger})$ inside
$\overline{\mathcal S_t}$.  Hence $V_i=\Pi_{c}V_i\Pi_{\bar t}$ with $\Pi_c$ and
$\Pi_{\bar t}$ the orthogonal projectors onto $\mathcal S_c$ and
$\overline{\mathcal S_t}$, and applying
$\operatorname{vec}(AZB)=(B^{T}\!\otimes A)\operatorname{vec}(Z)$ with
$\Pi_{\bar t}^{T}=\overline{\Pi_{\bar t}}=\Pi_t$ gives
$\operatorname{vec}(V_i)\in\operatorname{range}(\Pi_t\otimes\Pi_c)$ for every
$i$.  This standard support argument for partial traces
\citep[Lemma~B.4.1]{renner2005security} gives
$\operatorname{range}P^{\star}_U\subseteq\mathcal S_t\otimes\mathcal S_c$,
a space of dimension $\dim\mathcal S_t\cdot\dim\mathcal S_c\le k_tk_c=k$.  Since
$P^{\star}_U$ has rank exactly $k$ the inclusion is an equality, both factor
dimensions are exact, and $P^{\star}_U=\Pi_t\otimes\Pi_c\in\mathcal F$.

Conversely, if $P^{\star}_U=P_t\otimes P_c\in\mathcal F$ then
$M_c=\operatorname{tr}(P_t)\,P_c=k_tP_c$ and $M_t=\operatorname{tr}(P_c)\,P_t=k_cP_t$,
whose top-$k_c$ and top-$k_t$ eigenvalue sums are $k_ck_t=k$ and $k_tk_c=k$.  The
last equivalence, $P^{\star}_U\in\mathcal F\iff a=0$, is the degenerate case of
the previous proof.
\end{proof}

At $\Delta_k=0$ the bound vanishes for every $K$ and $P^{\star}_U$ is not
unique, so nothing follows; a numerically small $B_{\mathrm{cert}}$ is not an exact zero; and
when $K$ is an estimate the equivalence concerns the supplied $K$.  Where $B_{\mathrm{cert}}>0$
it remains a \emph{lower} bound on $a$.

\bibliographystyle{iopart-num}
\bibliography{references}

\end{document}